%% file: neurips_2026.tex
\documentclass{article}

\usepackage[final,main]{neurips_2026}
\usepackage{natbib}
\setcitestyle{authoryear}

\usepackage[utf8]{inputenc} %
\usepackage[T1]{fontenc}    %
\usepackage{hyperref}       %
\usepackage{url}            %
\usepackage{booktabs}       %
\usepackage{amsfonts}       %
\usepackage{nicefrac}       %
\usepackage{microtype}      %
\usepackage{xcolor}         %
\usepackage{graphicx}       %
\usepackage{amsmath}        %
\usepackage{amssymb}        %
\usepackage{algorithm}      %
\usepackage{algorithmic}    %
\usepackage{float}

\hypersetup{
    colorlinks=true,
    linkcolor=cyan,
    citecolor=cyan,
    urlcolor=cyan,
    breaklinks=true
}

\usepackage{caption}

\definecolor{bluecite}{HTML}{0875b7}
\hypersetup{
  colorlinks=true,
  citecolor=bluecite,
  linkcolor=magenta
}

\usepackage{graphicx}
\usepackage{wrapfig}
\usepackage{caption}
\usepackage{subcaption}
\usepackage{amsmath,amssymb}
\usepackage{array,multirow}
\usepackage{xspace}
\usepackage{tabularx}
\usepackage{float}
\usepackage{siunitx}
\usepackage[capitalise]{cleveref}
\usepackage{enumitem}

\newcommand{\atlas}{{\sc atlas}\xspace}
\newcommand{\compass}{{\sc compass}\xspace}
\newcommand{\sable}{{\sc sable}\xspace}
\newcommand{\ippo}{{\sc ippo}\xspace}
\newcommand{\mappo}{{\sc mappo}\xspace}
\newcommand{\sgbs}{{\sc sgbs}\xspace}
\newcommand{\cmaes}{{\sc cma-es}\xspace}

\title{Coordinating RL Agents through Scalable Inference-Time Search}

\author{
  Daniel Rajaonarivonivelomanantsoa$^{1,2}$\thanks{Equal contribution. Corresponding author: \texttt{d.rajaonarivonivelomanantsoa@instadeep.com}}~~~
  Oussama Hidaoui$^{1,3}$\footnotemark[1]~~~
  Refiloe Shabe$^{1}$ \\
  \textbf{Noah De Nicola}$^{1}$~~~
  \textbf{Claude Formanek}$^{1}$ ~~~
  \textbf{Ruan de Kock}$^{1}$ ~~~
  \textbf{Sasha Abramowitz}$^{1}$ \\
  \textbf{Omayma Mahjoub}$^{1}$~~
  \textbf{Arnol Fokam}$^{1}$~~
  \textbf{Simon Du Toit}$^{1}$~~
  \textbf{Asim Osman}$^{1}$~~
  \textbf{Siddarth Singh}$^{1}$ \\
  \textbf{Ulrich Mbou Sob}$^{1}$ ~~~
  \textbf{Willie Brink}$^{2}$ ~~~
  \textbf{Arnu Pretorius}$^{1,2}$\thanks{Equal supervision.} ~~~
  \textbf{Felix Chalumeau}$^{1}$\footnotemark[2] \\
  \\
  $^{1}$InstaDeep ~~~~~~~
  $^{2}$Stellenbosch University ~~~~~~~
  $^{3}$AIMS, South Africa
}

\begin{document}

\maketitle

\input{sections/00-abstract}
\input{sections/01-introduction}

\input{sections/02-related-work}

\input{sections/03-background}

\input{sections/04-method}

\input{sections/05-experiments}

\input{sections/06-conclusion}

\input{sections/07-acknowledgement}

\newpage
\bibliographystyle{abbrvnat}
\bibliography{references}

\newpage
\appendix
\crefalias{section}{appendix}
\crefalias{subsection}{appendix}
\crefalias{subsubsection}{appendix}

\input{sections/99-appendix}

\end{document}

%% file: sections/00-abstract.tex
\begin{abstract}
Multi-Agent Reinforcement Learning (MARL) is a powerful approach to large-scale systems control, such as power grids and traffic networks, where dozens to hundreds of agents must coordinate effectively. Furthermore, such systems often operate in digital or simulated settings, which allows for inference-time search to significantly improve upon zero-shot performance. A current leading approach in this setting is COMPASS, which builds a continuous family of policies conditioned on latent vectors that can be efficiently searched at test time, but requires all agents to share a single latent vector, limiting the space of reachable joint policies. We introduce ATLAS, a simple extension in which each agent conditions on its own latent vector while still optimising a joint objective. This expands the searchable policy space at negligible computational cost and requires no additional training. \textbf{ATLAS consistently sets a new state-of-the-art on a benchmark of 14 scenarios across three environments, scaling to teams of up to 200 agents, widely out of distribution.} Crucially, its lead sharpens with team size and compute, reaching up to a $45\%$ performance gain at scale.
\end{abstract}

\begin{figure}[H]
    \centering
        \includegraphics[width=0.72\textwidth]{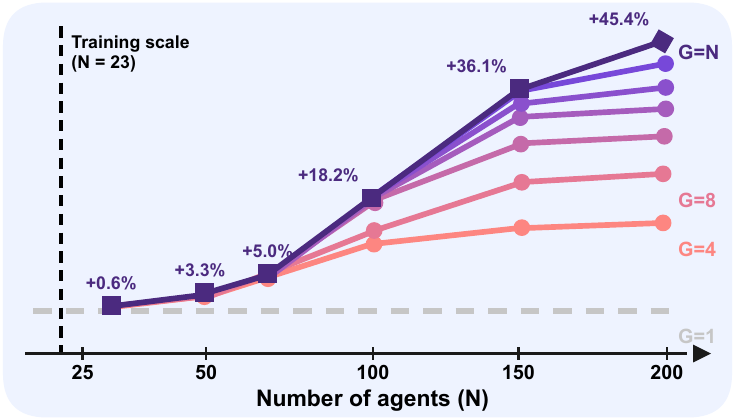}
        \caption{\textbf{ATLAS's improvement over state-of-the-art as team size grows to nearly $10\times$ the training scale.} \atlas allows groups of agents to condition on different latent strategies, which expands the searchable policy space and yields better adaptation at negligible extra cost.}
        \label{fig:money_plot}
\end{figure}

%% file: sections/01-introduction.tex
\section{Introduction}

Methods leveraging a pre-trained policy, and the available time and compute budget, to find a best possible solution to the given problem instance, are called inference strategies. They have been intensively used in Combinatorial Optimisation (CO) \citep{hottung2022efficient,choo2022simulationguided,chalumeau2023compass}, and recently in LLMs \citep{snell2024scaling, muennighoff2025s1, wu2025inferencescalinglawsempirical}, but tend to still be ignored by RL practitioners. They span several categories based on the strategy used to leverage the outcome of past attempts to inform the way the solution space is navigated; mainly stochastic sampling, tree searches, online fine-tuning and diversity-based methods.

Recent work has shed light on the under-usage of inference-time search in classes of problems where zero-shot training alone is likely to have theoretical boundaries (e.g. due to partial observability), and demonstrated the surprising amplitude of performance gains that can be obtained with as little as 30 seconds of extra compute~\citep{chalumeau2025breaking}.
A leading approach in this paradigm is \compass~\citep{chalumeau2023compass}, which constructs a continuous family of policies by conditioning a single policy on a latent variable that parameterises diverse behaviours. At deployment, it performs a search in this latent space, typically using the covariance matrix adaptation evolution strategy~\citep[\cmaes;][]{hansen2001cmaes} to identify the policy best suited to each specific problem instance. In the multi-agent setting, the same latent is shared across all agents, so that each agent conditions its behaviour on a common signal. However, while \compass defines a continuous and potentially infinite family of policies, this shared latent formulation imposes a strong coupling between agents and restricts the diversity of strategies explored at inference time, in particular when problem instances are out of distribution.

In this work, we show that this restriction can be relaxed. We observe that the \compass policy factorises over agents: each agent conditions only on its local observation and an associated latent variable, without directly observing the latents of other agents. This structure allows for different latents to be assigned to different agents, or groups of agents, at inference time without modifying the trained policy architecture. We formalise the method as \textbf{A}gent-\textbf{T}argeted \textbf{La}tent \textbf{S}earch, or \atlas. 

We design \atlas to provide two core improvements over \compass: (1) by creating a policy space beyond the one learned at training time, we expect the space to offer more options out of distribution, and (2) by offering more degrees of freedom as the number of agents grows, we expect \atlas to scale particularly well with the number of agents. Additionally, we note two convenient properties with \atlas: it can reuse pre-trained \compass checkpoints, meaning that no retraining is needed. Furthermore, it still relies on \cmaes, which has negligible compute and memory costs compared to environment interactions, making the process effectively free, in scenarios where any other alternative like tree search or online fine-tuning would simply be infeasible. Our code is accessible at \url{https://sites.google.com/view/atlas-inference-time-search}.

\textbf{Our contributions are as follows}: 
\begin{itemize}
    \item We propose \atlas, a latent search inference strategy that operates at the agent level and expands the searchable policy space at inference time without retraining.
    \item We demonstrate that \atlas consistently sets a new state-of-the-art, across three diverse environments consisting of a total of 14 scenarios.
    \item We show that progressively increasing the granularity of search, by reducing the number of agents per latent group, enables graceful adaptation to team sizes up to 8.7$\times$ larger than that of training; a highly sought-after property for large-scale out-of-distribution deployment.
    \item We conduct in-depth analyses into the latent space search and state space exploration, establishing that searching the right policy space is fundamental.
\end{itemize}

%% file: sections/02-related-work.tex
\section{Related Work}

\paragraph{Inference Strategies} Inference strategies leverage a trained policy under a fixed time and compute budget to find the best solution to a single instance. Several methods search the solution space via simulation-guided beam search \citep[SGBS;][]{choo2022simulationguided} or sequential Monte Carlo policy optimisation \citep{macfarlane2024spo}. Other methods adapt the policy to the current instance during inference. This can be done via online fine-tuning of all~\citep{Bello16} or a subset~\citep[EAS;][]{hottung2022efficient} of parameters, by dynamically adjusting the action distribution from the outcomes of previous attempts without touching the parameters of the model~\citep[MEMENTO;][]{chalumeau2025memento}, or by searching a learned family of diverse policies~\citep{poppy, chalumeau2023compass, hottung2024polynet}. \citet{chalumeau2025breaking} provide the first systematic study of inference-time search in MARL. However, the methods they evaluate are single-agent strategies applied directly to the multi-agent setting. To our knowledge, no inference-time search method has been designed specifically for MARL. Per-agent adaptation has nonetheless been studied within MARL, but not as an inference strategy.

\paragraph{Out-of-Distribution Generalisation at Scale} A desirable property of MARL systems is deployability at scales beyond those seen during training. While methods with Centralised Training, Decentralised Execution~\citep{lowe2017multi,DBLP:journals/corr/abs-1803-11485} implicitly target this, others address team-size generalisation directly. Population curricula grow the team during training~\citep{long2020epc}; permutation-invariant or equivariant architectures enable scaling and transfer learning across varying team sizes~\citep{liu2020pic, hao2023hpn}; entity-wise factorisation shares value patterns across team sizes~\citep{iqbal2021refil}; coach-player frameworks handle dynamic team composition~\citep{liu2021copa}; role decomposition transfers up to $3\times$ training scale~\citep{wang2020rode}; hypernetworks add per-agent heterogeneity to a shared backbone~\citep{guo2025heterogeneous}; and~\citet{mahajan2022generalization} provide theoretical bounds. All operate at training time; \atlas is complementary, scaling MARL at inference time on a pre-trained checkpoint.

\paragraph{Agent-Level Adaptation} 
Most prior work on adaptation at the agent level in MARL has been developed under the ad hoc teamwork and zero-shot coordination settings~\citep{yourdshahi2018largescaleadhoc, hu2020otherplay, lupu2021trajectory, mirsky2022adhoc, wang2024nagent, long2024roleplaylearningadaptive, hammond2025symmetrybreaking, ruhdorfer2025overcooked}, where the objective is to learn a policy that cooperates with previously unseen agents. This is orthogonal to our setting: we instead spend the inference budget improving performance on a single problem instance. \citet{wang2020rode} perform per-agent role decomposition and demonstrate transfer to environments with three times as many agents, but as a training-time scalability mechanism rather than an inference strategy.

%% file: sections/03-background.tex
\section{Background}

\subsection{Problem Setting}

\paragraph{Cooperative MARL}
We formalise multi-agent coordination problems as decentralised partially observable Markov decision processes (Dec-POMDPs)~\citep{kaelbling1998planning, bernstein2002complexity}, represented by the tuple $\langle \mathcal{I}, S, A, P, R, \Omega, O, \gamma \rangle$. In this framework, $\mathcal{I} = \{1, \dots, n\}$ denotes the set of agents, $S$ is the environment's state space, and $A = \prod_{i \in \mathcal{I}} A_i$ is the joint action space. 
At each discrete timestep $t$, the environment transitions according to $P(s_{t+1} \mid s_t, \mathbf{a}_t)$ given a joint action $\mathbf{a}_t \in A$, yielding a shared scalar reward $r_t = R(s_t, \mathbf{a}_t)$. 
Each agent $i$ receives a local observation $o_{i,t} = O(s_t, i) \in \Omega$ and conditions its individual policy $\pi_i(a_{i,t} \mid \tau_{i,t})$ on its private action-observation history $\tau_{i,t} \in (\Omega \times A_i)^*$. 
The joint policy is denoted by $\boldsymbol{\pi} = \langle \pi_1, \dots, \pi_n \rangle$.

\paragraph{Training Phase} We assume a distribution $\mathcal{D}$ of problem instances available for sampling during training. A joint policy $\boldsymbol{\pi}_\theta$, parameterised by $\theta$, is trained to maximise the expected return over this distribution across a horizon $H$:
\begin{equation}
    \mathcal{J}(\boldsymbol{\pi}_\theta) = \mathbb{E}_{\rho \sim \mathcal{D}, \boldsymbol{\pi}_\theta} \left[ \sum_{t=0}^H \gamma^t R(s_t, \mathbf{a}_t) \right].
\end{equation}

\paragraph{Inference Phase} After training, a specific problem instance $\rho$ is drawn from a distribution $\mathcal{D}'$. Inference is governed by strict budgets: a wall-clock time limit $T_{\text{max}}$ and a parallel compute capacity $B_{\text{max}}$. An inference strategy is defined as a function $I : (\rho, \boldsymbol{\pi}_\theta, B_{\text{max}}, T_{\text{max}}) \mapsto (\mathbf{a}^*_1, \dots, \mathbf{a}^*_H)$ that utilises the base policy $\boldsymbol{\pi}_\theta$ alongside search, adaptation, or optimisation methods to determine a high-quality action sequence. The objective is to maximise the return for the fixed instance $\rho$:
\begin{equation}
    \mathcal{J}(I) = \sum_{t=0}^H R(s_t, \mathbf{a}^*_t) \quad \text{s.t.} \quad \text{Cost}(I) \le B_{\text{max}}, \text{Time}(I) \le T_{\text{max}}.
\end{equation}
Unlike standard cooperative MARL focused on zero-shot performance, this formulation evaluates strategies based on their ability to further improve solutions across multiple attempts under a given inference budget~\citep{chalumeau2025breaking}.

\subsection{COMPASS}

Unlike standard RL approaches that deploy a single pretrained policy $\pi_\theta$, \compass~\citep{chalumeau2023compass} is an inference-time strategy that constructs a continuous family of latent-conditioned policies to improve adaptability at deployment time. It augments a base policy with an additional input variable $z \in \mathcal{Z} = [-1,1]^d$, defining the policy as $\pi_\theta(a \mid s, z)$, where $z \sim \mathcal{U}(\mathcal{Z})$ during training.

This formulation establishes a policy family $\{\pi_\theta(\cdot \mid \cdot, z)\}_{z \in \mathcal{Z}}$ in which each latent $z$ induces specialised behaviour suited for different problem instances. During training, multiple latent vectors are sampled per instance, and learning updates are applied only to the best-performing one. This selective gradient~\citep{poppy} naturally drives behavioural specialisation across the latent space without requiring explicit diversity regularisation.

At inference time, the policy parameters $\theta$ remain fixed, and adaptation is framed as an optimisation problem over the latent space $\mathcal{Z}$. Specifically, \cmaes is employed to search for an optimal latent $z^*$ that maximises performance on a given instance. This enables per-instance adaptation by selecting a specialised policy from the learned family without modifying the underlying network weights.

In the multi-agent setting, current implementations of \compass enforce a shared latent variable across all agents. The joint policy $\boldsymbol{\pi}_\theta$ factorises as:
\begin{equation}
    \boldsymbol{\pi}_\theta(\mathbf{a} \mid \mathbf{s}, z) = \prod_{m=1}^{N} \pi_\theta(a^m \mid o^m, z).
\end{equation}

Sharing a single latent across all agents was a natural design choice when first adapting \compass to the multi-agent setting: it directly mirrors the single-agent formulation, promotes coordinated behaviour by anchoring all agents to a common strategy, and keeps the dimension of the search space low enough for \cmaes to locate a strong latent within a limited compute budget. On in-distribution instances, the latent space captures the specialisations the search needs to exploit. Out of distribution, however, it can only express the strategies seen at training time, and performance is fundamentally capped by their diversity. Lifting this bottleneck is the focus of this work.

%% file: sections/04-method.tex
\section{Agent-Targeted Latent Search}

\atlas aims at lifting the single latent bottleneck without retraining: by assigning each agent its own latent during inference, the same pre-trained checkpoint exposes a combinatorially larger joint policy space for search. Crucially, each individual latent remains in-distribution for the policy network. The novelty lies in their joint configuration, recombining trained per-agent behaviours into global strategies that a shared latent cannot reach.

\begin{figure}[h]
    \centering
    \includegraphics[width=\textwidth]{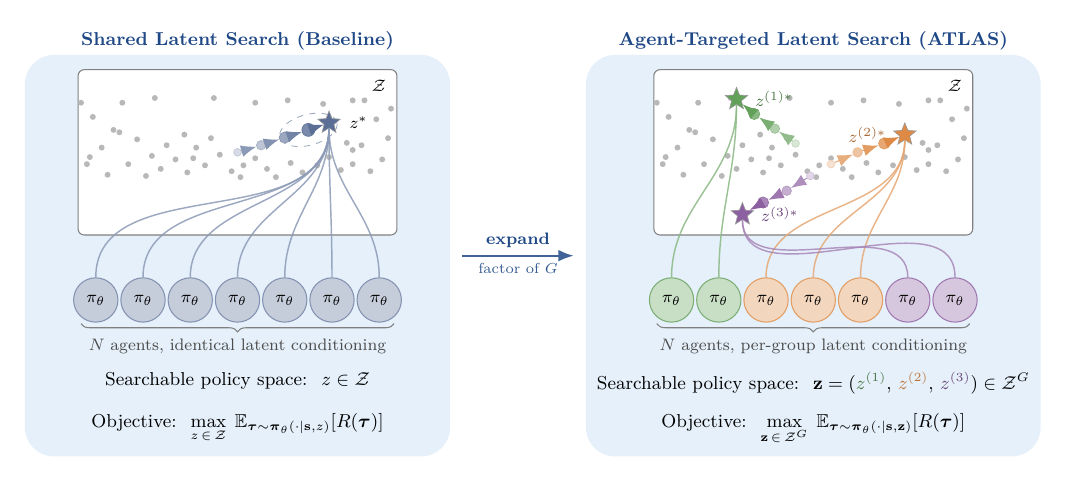}
    \caption{\textbf{Agent-Targeted Latent Search.}
\emph{Left:} the shared-latent baseline conditions all $N$ agents on a single latent $z \in \mathcal{Z}$. \emph{Right:} \atlas partitions the agents into $G$ groups (here $G=3$, colour-coded) and assigns each group its own latent $z^{(g)}\in\mathcal{Z}$. The joint conditioning vector $\mathbf{z} = (z^{(1)}, z^{(2)}, z^{(3)})$ lives in the Cartesian product space $\mathcal{Z}^G$. A single joint \cmaes drives $G$ projected trajectories towards group-specific optima $z^{(g)*}$, navigating an inference-time search space that is strictly larger than the baseline's. The parameter-shared policy $\pi_\theta$ is unchanged across both settings. \atlas purely performs strategy recombination at deployment and requires no retraining of the base policy.}
    \label{fig:method}
\end{figure}

\paragraph{Expanding the Searchable Policy Space}

We consider a base policy trained according to the standard \compass procedure, where all agents are conditioned on a single, shared latent variable $z \sim \mathcal{U}(\mathcal{Z})$. \atlas relaxes the shared-latent constraint at inference time by partitioning the $N$ agents into $G$ groups, where each group $g \in \{1, \dots, G\}$ is assigned its own independent latent variable $z^{(g)} \in \mathcal{Z}$. This results in a joint conditioning vector that lies in the Cartesian product space:
\begin{equation}
    \mathbf{z} = (z^{(1)}, \dots, z^{(G)}) \in \mathcal{Z}^G.
\end{equation}

Under this formulation, the joint policy factorises as:
\begin{equation}
    \boldsymbol{\pi}_\theta(\mathbf{a} \mid \mathbf{s}, \mathbf{z}) = \prod_{m=1}^{N} \pi_\theta(a^m \mid o^m, z^{(g(m))}),
\end{equation}
where $g(m)$ denotes the group assignment of agent $m$. Note that the number of groups $G$ is configurable, with $G=N$ corresponding to a unique latent per agent, the most flexible configuration of \atlas, whereas $G=1$ reverts back to \compass as a special case. By expanding the strategy space from $\mathcal{Z}$ to $\mathcal{Z}^G$, \atlas increases the diversity of joint behaviors that can be expressed by the policy family, allowing more complex coordination patterns to be discovered during search.

\paragraph{Preserving the Training-Inference Interface}

A potential concern when assigning group-specific latents is whether the resulting joint policy suffers from a distribution shift, given that the base policy was trained exclusively with a single shared latent. However, because each agent $m$ is conditioned only on its local observation $o^m$ and a latent variable, the local policy mapping $\pi_\theta(a^m \mid o^m, z)$ remains consistent with the training interface. At inference time, replacing the shared $z$ with a group-specific $z^{(g)}$ with the same dimensionality does not alter the input dimensionality or the semantic structure of the agent's task; from the perspective of an individual agent, the input remains a valid $(o^m, z)$ pair from the training distribution.

Consequently, \atlas does not require retraining. Instead, it performs a form of strategy recombination: finding combinations of latent-conditioned strategies that are complementary when paired together, that represent a joint strategy for a specific instance, not readily reachable by a single shared latent.

\paragraph{Searching the Expanded Space}

To navigate the expanded strategy space, we partition the $N$ agents into $G$ groups at the start of the search process and keep this partition fixed throughout the inference procedure. Random grouping can be suboptimal when $G<N$, however finding a meaningful grouping is not practical: the right grouping is not known a priori, differs by scenario, and the number of possible partitions is combinatorial; we investigate this in \cref{app:ablation-grouping}. To ensure that agent interactions are captured in the search, we perform a single joint \cmaes optimisation over the $(G \times d)$-dimensional joint latent vector $\mathbf{z} = (z^{(1)}, \dots, z^{(G)})$. We show in \cref{app:ablation-compute} that searching this expanded space with \cmaes costs negligible extra compute or memory at deployment. To assess the sensitivity of our results to the choice of optimiser, we studied three alternatives: OpenAI-ES~\citep{salimans2017evolution} and sep-\cmaes~\citep{ros2008simple} perform similarly to \cmaes, while the quality-diversity approach performs worst (see \cref{app:ablation-optimiser}). 

The optimisation objective is to identify the joint latent that maximises the expected return:
\begin{equation}
    \mathbf{z}^* = \arg\max_{\mathbf{z} \in \mathcal{Z}^G} \mathbb{E}_{\tau \sim \boldsymbol{\pi}_\theta(\cdot \mid \cdot, \mathbf{z})}[R(\tau)],
\end{equation}
where the trajectories $\tau$ are generated by agents executing local policies $\pi_\theta(\cdot \mid o^m, z^{(g(m))})$. 

Performing joint optimisation over the Cartesian product space $\mathcal{Z}^G$ allows the \cmaes covariance matrix to adapt to correlations between group behaviours: it can discover how a specific strategy in one group interacts with the strategy of others. This allows coordinated joint strategies to emerge without requiring explicit communication protocols between agents. We describe the per-group search algorithm in detail in \cref{app:algorithm}.

%% file: sections/05-experiments.tex
\section{Experiments}
\label{sec:experiments}

In this section, we evaluate the performance of \atlas across a challenging MARL benchmark, perform experiments to understand how \atlas scales with the number of agents and available compute, and finally, provide analyses of \atlas's latent search and exploration capacity.

\begin{wrapfigure}{r}{0.40\textwidth}
    \vspace{0.3\baselineskip}
    \centering
    \includegraphics[width=\linewidth]{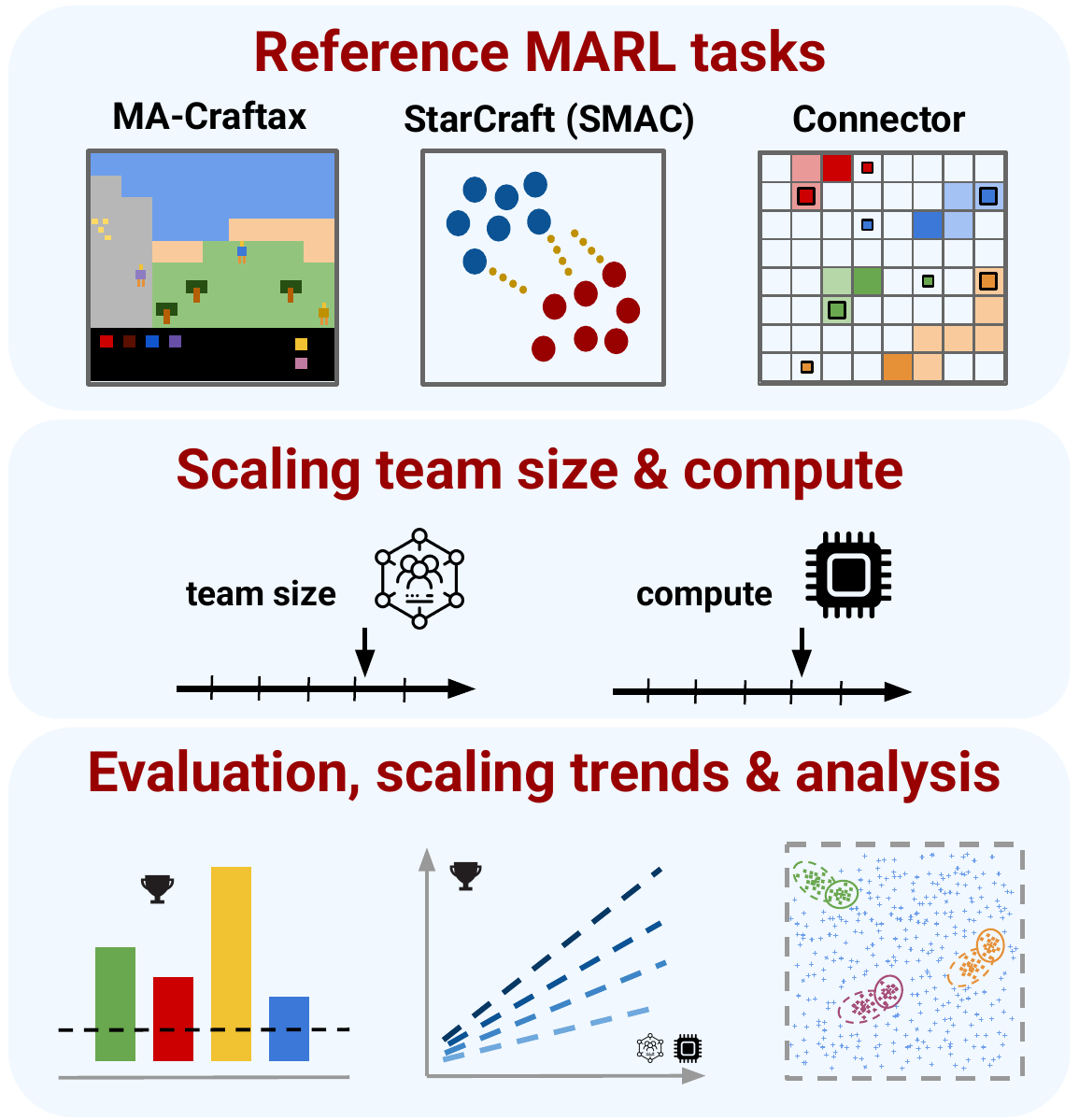}
    \caption{\textbf{Overview of our evaluation tasks and experimental study.}}
    \label{fig:experimental-overview}
    \vspace{0.3\baselineskip}
\end{wrapfigure}

\paragraph{Tasks \& Inference budget} We evaluate \atlas on three partially observable cooperative environments: Connector~\citep{bonnet2023jumanji}, where $N$ agents must connect starting positions to $N$ targets; SMAX~\citep{rutherford2024jaxmarl, ellis2023smacv2}, a tactical combat benchmark; and Multi-Agent Craftax~\citep{omari2025multiagentcraftaxbenchmarkingopenended}, a procedurally generated open-ended survival task requiring long-horizon resource management and coordination. We focus on out-of-distribution generalisation and larger team sizes: we evaluate on the largest agent counts reported in the literature and introduce new scenarios with larger teams where feasible. We adopt the upper range of inference budgets from~\citet{chalumeau2025breaking}, fixing the time budget to \num{300} seconds and the compute capacity to \num{64} parallel attempts. All runs use \texttt{NVIDIA-H100-80GB-HBM3} GPUs (some on a \texttt{MIG-3g.40gb} slice), with hardware fixed across methods. We report results over \num{128} seeds per configuration. Per-task step budgets are listed in \cref{app:budgets} and an in-depth description of the environments is provided in \cref{app:task_details}.

\paragraph{Baseline} For the tasks and budget considered, \compass is the strongest established inference-time search method, outperforming online fine-tuning~\citep{Bello16} and \sgbs~\citep{choo2022simulationguided} by a significant margin~\citep{chalumeau2025breaking}. We therefore adopt it as our primary baseline. We also report per-agent latents sampled without search, to answer whether the gain comes from the diversity of per-agent random behaviour rather than from searching the structure in the expanded space. \cref{app:additional_baselines} provides further baselines, including standard MARL algorithms.

\paragraph{Base policies and COMPASS checkpoints} We use the leading MARL algorithm Sable~\citep{mahjoub2024sable} as base policy. \compass checkpoints are obtained with the exact same protocol as~\citet{chalumeau2025breaking}, with $23$ agents for Connector and 10 agents for SMAX. For Multi-Agent Craftax, we use the cooperative scenario with $3$ agents, train a Sable policy for $1$ billion steps following~\citet{omari2025multiagentcraftaxbenchmarkingopenended}, then train \compass on top of this policy for \num{100} million steps. Hyperparameters follow prior work; full values are reported in Appendix~\ref{app:hyperparams}.

\subsection{Benchmarking ATLAS across environments}

\begin{figure}[h]
    \centering
    \makebox[\textwidth][c]{\includegraphics[width=1.08\textwidth]{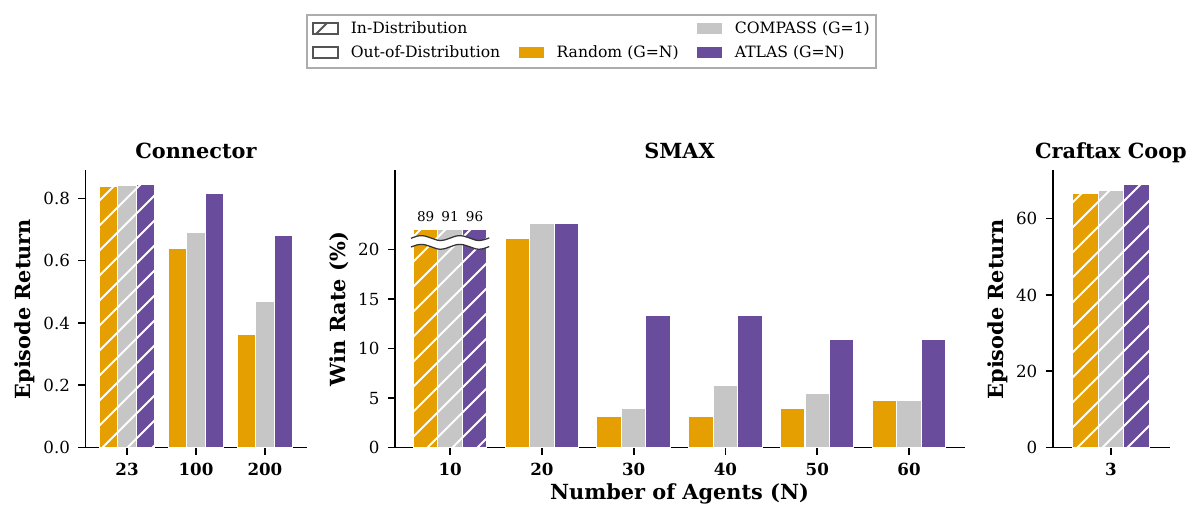}}
    \caption{\textbf{ATLAS leads COMPASS at every scale, in- and out-of-distribution.} At training scales (hatched bars), \atlas already shows a tangible improvement. As we scale to more agents, the expanded policy space delivers larger gains. The random latent baseline is competitive in distribution but falls well behind \atlas out of distribution. Intervals are \num{95}\% bootstrap intervals of the mean over the \num{128} seeds, computed with the stratified bootstrap of \citet{agarwal2021precipice}; values and intervals are reported in \cref{app:error_bars}.
    }
    \label{fig:connector-id}
\end{figure}

We evaluate \atlas against \compass across scenarios that span the training distribution and substantially larger teams. The goal is twofold: measure \atlas's out-of-distribution generalisation gains, and verify whether in-distribution performance also improves.

\paragraph{Experimental setup.} For in-distribution evaluation on Connector, we train and evaluate at the same team size of $N=23$. To evaluate out-of-distribution generalisation, we use the checkpoint trained with $N=23$, and evaluate it at $N=100$ and $N = 200$; similarly for SMAX, at larger team sizes that are out-of-distribution we use the $N=10$ trained checkpoint; and for Multi-Agent Craftax-Coop we only consider the $N=3$ setting. We compare \compass ($G=1$) against \atlas ($G=N$) and against per-agent latents sampled without search at $G=N$, and report the win rate for SMAX, and the episode return for Connector and Multi-Agent Craftax-Coop shown in Fig.~\ref{fig:connector-id}.

\paragraph{Discussion} At training scale on Connector ($N=23$), both methods perform near-optimally with relative difference under $0.5\%$, indicating that the optimal strategy remains within the reachable search space $\mathcal{Z}$ for such a relatively easy task. On Multi-Agent Craftax, a very challenging long-horizon survival environment with procedural generation, \atlas still improves on \compass at a smaller scale of $N=3$. The pattern emerges when scaling beyond the training distribution: on Connector, \atlas achieves $18.2\%$ and $45.4\%$ relative improvements at $N=100$ ($4.3\times$ training scale) and $N=200$ ($8.7\times$ training scale), respectively. On SMAX, the expressivity advantage persists at larger team sizes (20-60 units), with \atlas outperforming \compass by $+3$ to $+10$ percentage points in win rate. These results demonstrate that as task difficulty increases, whether due to environmental complexity, larger teams, or out-of-distribution deployment, the optimal strategy requires greater expressivity than what the shared search space $\mathcal{Z}$ can provide. We also evaluate distribution shift beyond team size, by varying grid size and reward structure at fixed team size. The results, reported in \cref{app:ablation-ood-stress}, demonstrate that the generalisation capacity of our method is not limited to the team size.

\subsection{Scaling Numbers of Agents and Latent Groups}
\label{sec:scaling_law_1}

We hypothesise that agent-targeted search expands the effective policy space at inference time. By conditioning each group on an independent latent, \atlas searches over $\mathcal{Z}^G$ rather than the constrained space $\mathcal{Z}$, providing greater adaptation power. This becomes critical out-of-distribution, where optimal strategies may differ substantially from those effective at training scale. We investigate how this manifests as we vary $G$ and scale agent counts beyond the training distribution.

\begin{wrapfigure}[16]{r}{0.54\textwidth}
    \vspace{-1.5\baselineskip}
    \centering
    \includegraphics[width=\linewidth]{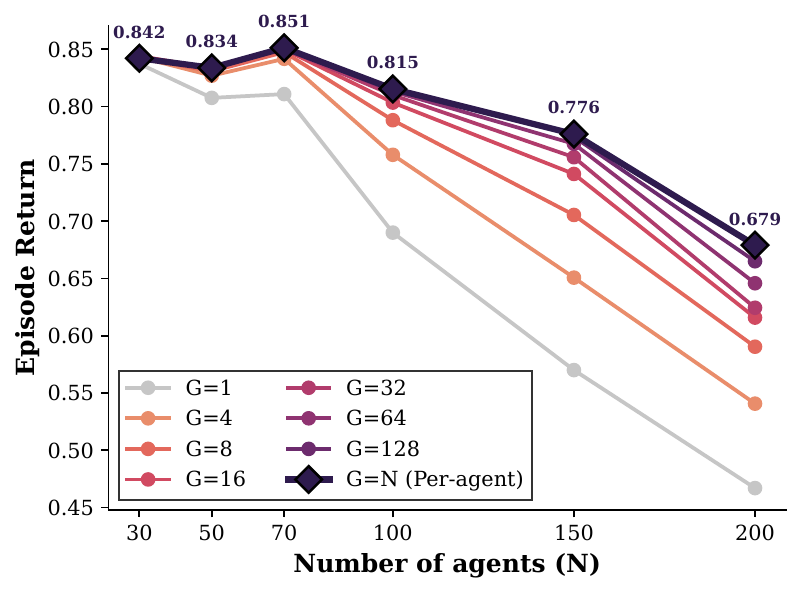}
    \caption{\textbf{Out-of-distribution robustness improves with search granularity.} The gap between group counts widens with $N$: at $N=200$, \compass falls to $0.47$, and return rises monotonically with $G$ to $0.68$.}
    \label{fig:connector_scaling_group}
    \vspace{-1.8\baselineskip}
\end{wrapfigure}

\paragraph{Experimental setup} To investigate how performance scales with number of agents ($N$) and number of groups ($G$), we evaluate multiple group configurations across varying team sizes on Connector using the $N=23$ checkpoint. We evaluate eight group configurations, $G \in \{1, 4, 8, 16, 32, 64, 128, 200\}$ across six team sizes, $N \in \{30, 50, 70, 100, 150, 200\}$, with $G$ bounded by $N$. Performance is measured by the return and reported in Fig.~\ref{fig:connector_scaling_group}, with the relative difference shown in Fig.~\ref{fig:money_plot}.

\paragraph{Discussion} The rapid degradation of \compass as \(N\) increases reveals a fundamental limitation: return drops from $0.84$ to $0.47$ (a $44\%$ degradation) as team size grows from \(N=30\) to \(N=200\), which illustrates the limited adaptation capacity under the shared latent constraint.
 However, introducing even a small amount of independence (\(G=4\)) unlocks substantial performance gains, and further increasing \(G\) progressively mitigates degradation. In particular, \(G=N\) achieves the best performance and degrades more gracefully with scale from $0.842$ to $0.679$. The gap between \(G=1\) and \(G=N\) widens as agent count increases: while $G=N$ provides only a marginal gain at $N=30$, where the baseline is already near-optimal, it yields large gains as the number of agents increases. This trend suggests that a shared latent becomes a critical bottleneck as tasks scale.
A key consequence of this restricted diversity is that the latent search is prone to converge to suboptimal behaviours.

\vspace{2.5\baselineskip}
\subsection{Scaling Compute Capacity}

\begin{wrapfigure}{r}{0.54\textwidth}
    \vspace{-1\baselineskip}
    \centering
    \includegraphics[width=\linewidth]{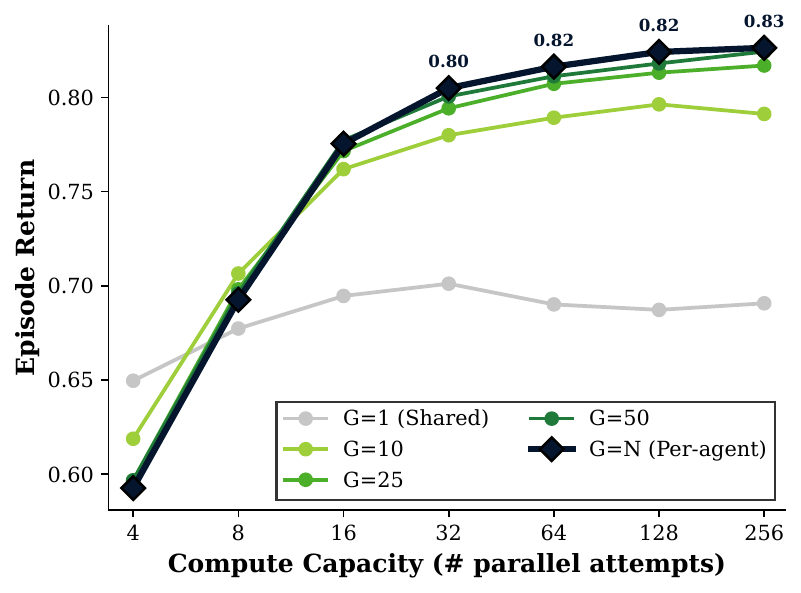}
    \caption{\textbf{ATLAS advantage compounds with compute.} At capacity 8, the search already capitalises on the expanded space to find better strategies, and the gap widens as compute grows.}

    \label{fig:compute_scaling}
    \vspace{-1.\baselineskip}
\end{wrapfigure}

At deployment, wall-clock time is typically bounded, whereas compute allocation can be scaled. Methods that convert this extra compute into measurable performance gains therefore hold a clear advantage. \atlas was designed with exactly this lever in mind: increasing $G$ enlarges the search space, exposing more high-quality strategies that additional compute can find. We verify this property empirically.

\paragraph{Experimental setup} To investigate how performance scales with compute capacity under out-of-distribution conditions, we evaluate multiple group configurations across varying compute capacity on Connector at $N=100$ agents using the $N=23$ checkpoint. We vary the \cmaes population size from $\lambda = 4$ to $\lambda = 256$, corresponding to different compute capacity. We evaluate five group configurations, $G \in \{1, 10, 25, 50, 100\}$ across seven population sizes, $\lambda \in \{4, 8, 16, 32, 64, 128, 256\}$. Performance is measured by the return (accumulated reward over the episode) and reported in Fig.~\ref{fig:compute_scaling}.

\paragraph{Discussion} The shared latent saturates: $G=1$ plateaus around $\lambda=32$ and stays below every other configuration even at $\lambda=256$, where \cmaes obtains high-fidelity estimates and stable covariance updates within $\mathcal{Z}$. What limits it at $N=100$ agents is the expressivity of $\mathcal{Z}$, not the budget: a single shared latent cannot represent the recombined joint policy that per-agent search composes. Sec.~\ref{sec:analysis} shows this directly: the per-agent groups diverge into separate regions of $\mathcal{Z}$ rather than collapsing together, and visit a broader region of state space than the shared latent reaches. \compass scales with compute under the training distribution~\citep[\S~4.3]{chalumeau2025breaking}; at $4.3\times$ that scale, it no longer does. Neither adding diversity to the shared latent (\cref{app:ablation-diversity}) nor enlarging the shared latent space (\cref{app:ablation-space}) closes the gap.

Additionally, higher values of $G$ scale effectively with compute by searching over the expanded space $\mathcal{Z}^G$, which contains strategies inaccessible by the shared search.  
The optimisation dynamics reveal a clear pattern: at $\lambda=4$, $G=100$ performs worse than $G=1$ ($0.59$ vs $0.65$ at $\lambda=4$) as \cmaes struggles with noisy updates in the expanded space $\mathcal{Z}^{100}$. This reverses by $\lambda=16$, where $G=100$ ($0.78$) surpasses $G=1$'s ceiling ($0.70$). The crossover demonstrates that while higher-dimensional spaces require more compute to optimise, this cost is quickly amortised: expressivity trumps compute intensity when sufficient search budget is available.

\begin{wrapfigure}{r}{0.54\textwidth}
    \vspace{-1.0\baselineskip}
    \centering
    \includegraphics[width=\linewidth]{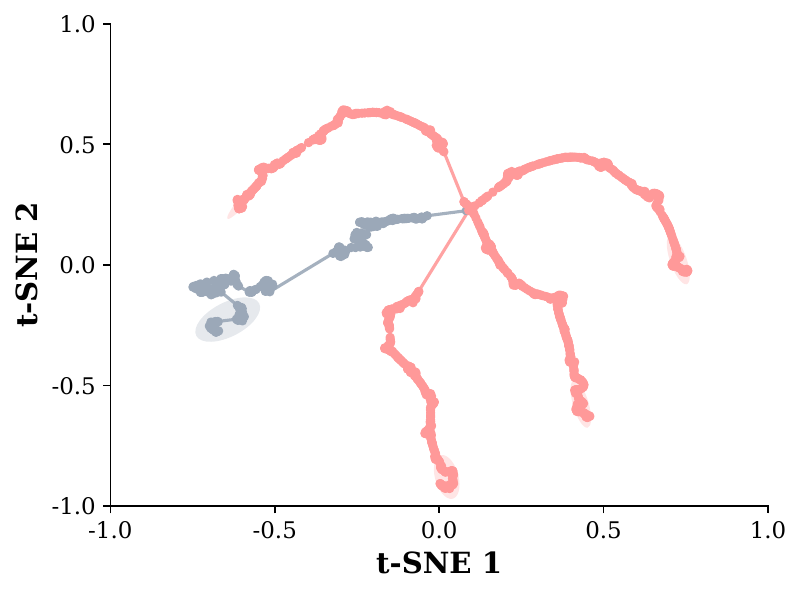}
    \caption{\textbf{Independent latent groups expand into distinct regions of the latent space.} }
    \label{fig:latent_trajectory_adjusted}
    \vspace{-1.8\baselineskip}
\end{wrapfigure}

\subsection{Analysis}
\label{sec:analysis}
In the results, \atlas ($G=N$) consistently outperforms \compass ($G=1$), with gains scaling with agent count and task complexity. To understand why, we analyze how independent group optimisation explores latent and state space differently. Visualising $G=N$ is impractical, so we use \atlas with $G=4$: enough groups to observe separation and diversity, but tractable to visualise.

\paragraph{Latent diversity}Our claim is that per-agent search expands the searchable strategy space from $\mathcal{Z}$ to $\mathcal{Z}^G$. To verify that groups genuinely explore different strategies rather than collapsing to identical latents, we visualise \cmaes trajectories in Fig.~\ref{fig:latent_trajectory_adjusted}. \compass explores a single compact region within $\mathcal{Z}$, while \atlas with $G = 4$ (salmon pink, four independent groups) discovers spatially separated regions that diverge over optimisation. This divergence demonstrates that the groups are exploring distinct behavioural strategies across a much larger region of latent space. The expanded space $\mathcal{Z}^G$ provides access to a broader range of strategies than $\mathcal{Z}$. This increased expressiveness directly explains the performance gains observed in our experiments: by allowing each group to independently select from $\mathcal{Z}$, the search discovers better strategies through diverse latent configurations unreachable by \compass.
\begin{wrapfigure}[16]{r}{0.54\textwidth}
    \vspace{-1.5\baselineskip}
    \centering
    \includegraphics[width=\linewidth]{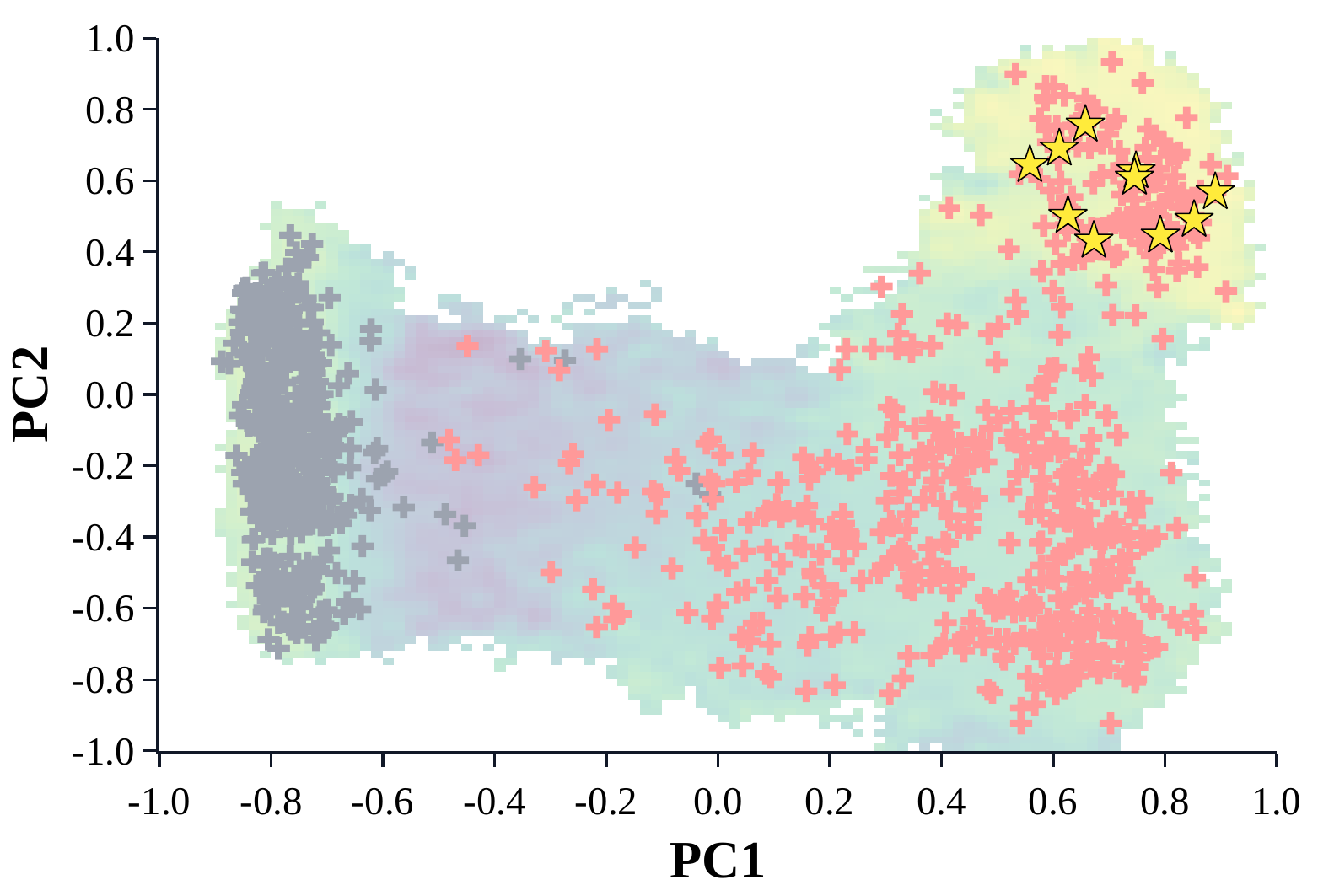}
    \caption{\textbf{ATLAS explores more of the state space}, surfacing higher-quality solutions.}
    \label{fig:state_exploration}
    \vspace{-1.8\baselineskip}
\end{wrapfigure}
\paragraph{State space exploration} Having verified that agent groups discover diverse latent strategies, we now show that this diversity translates into broader state space exploration. On Connector, we visualize states visited during \cmaes search, projected into 2D using PCA (Fig.~\ref{fig:state_exploration}). \compass (grey dots) contracts to a narrow region without much exploration, while \atlas with $G = 4$ (salmon pink dots) discovers new regions, not only covering more territory but shifting toward higher-reward regions.
To quantify this state coverage across instances, we measure the convex hull area of visited states over time. We find that both methods start with overlapping exploration, but \compass rapidly contracts to near-zero coverage while \atlas with $G = 4$ continues exploring distinct state-space regions throughout the search. For more details see Appendix~\ref{app:state space exploration}.

%% file: sections/06-conclusion.tex
\section{Conclusion}

We present \atlas, a per-agent latent search that, at inference time, expands the reachable joint strategy space from $\mathcal{Z}$ to $\mathcal{Z}^G$ by assigning each agent group its own latent and searching the joint space with \cmaes. Because \atlas reuses pre-trained \compass checkpoints, it requires no retraining and searches the expanded policy space efficiently, at negligible compute and memory cost.

Across three diverse cooperative environments, \atlas consistently outperforms \compass. This advantage grows along two axes: with team size, where \compass degrades rapidly while \atlas adapts gracefully out of distribution; and with the number of groups, where $G=N$ delivers both the strongest performance and the most graceful scaling. \atlas also makes effective use of additional inference compute, whereas shared search saturates early and cannot close the gap even with substantially more compute. These results establish \atlas as the new state-of-the-art for inference-time search in cooperative MARL. \atlas groups converge on spatially separated regions of the latent space and cover a substantially broader, higher-reward portion of the state space than shared search. This diversity is crucial out of distribution, where searching in the right space dominates search intensity.

\paragraph{Limitations} We identify two related limitations. First, at low compute capacity, \cmaes has too few samples to update its distribution and explore the expanded space, and per-agent search falls behind: in that regime the shared latent COMPASS is the better choice. Second, even with enough capacity the expanded space remains large, so
\atlas at $G=N$ improves slowly because the optimisation problem is harder. This matters most for budget-constrained deployment.

\paragraph{Future Work} To address the harder optimisation of the larger space, one direction is to reduce its dimension. As the team grows it is unlikely that every agent needs a distinct role, so many directions in $\mathcal{Z}^N$ are redundant. Projecting the expanded space onto a smaller subspace, in which agents that behave alike share a latent, would keep what $G=N$ reaches at a cost that fits the budget. A second direction is to study other forms of distributional shift.

%% file: sections/07-acknowledgement.tex
\acksection
{
We thank our MLOps team for developing our model training and experiment orchestration platform \href{https://aichor.ai/}{AIchor}. We thank the Python and JAX communities for developing tools that made this research possible. We thank the anonymous reviewers for their constructive feedback and valuable suggestions.

\paragraph{Funding.} This work was funded by InstaDeep.

\paragraph{Competing interests.} All authors affiliated with InstaDeep were employed by, or interns at, InstaDeep while this work was carried out. The authors declare no other competing interests.
}

%% file: sections/99-appendix.tex
\section*{Appendix}

\section{Inference Budgets}
\label{app:budgets}

Tables~\ref{tab:budgets_main} and~\ref{tab:budgets_scaling} report the step budgets used in our experiments. All runs use a fixed 300-second wall-clock time budget under \texttt{NVIDIA-H100-80GB-HBM3}. Population size is $\lambda=64$ throughout, except in the compute scaling experiment (Table~\ref{tab:budgets_scaling}).

\begin{table}[H]
\centering
\caption{Step budgets for the main evaluation experiments ($\lambda=64$, 300\,s time budget).}
\label{tab:budgets_main}
\begin{tabular}{llrr}
\toprule
Environment & Task & $N$ & Step budget \\
\midrule
\multirow{7}{*}{Connector}
  & \texttt{con-15x15x23a}  & 23  & 34{,}000 \\
  & \texttt{con-17x17x30a}  & 30  & 39{,}424 \\
  & \texttt{con-22x22x50a}  & 50  & 27{,}456 \\
  & \texttt{con-24x24x70a}  & 70  & 27{,}200 \\
  & \texttt{con-31x31x100a} & 100 & 21{,}120 \\
  & \texttt{con-38x38x150a} & 150 & 14{,}528 \\
  & \texttt{con-44x44x200a} & 200 & 11{,}392 \\
\midrule
\multirow{2}{*}{SMAX}
  & \texttt{smacv2\_10\_units} & 10 & 74{,}304 \\
  & \texttt{smacv2\_20\_units} & 20 & 64{,}064 \\
  & \texttt{smacv2\_30\_units} & 30 & 39{,}424 \\
  & \texttt{smacv2\_40\_units} & 40 & 27{,}776 \\
  & \texttt{smacv2\_50\_units} & 50 & 21{,}504 \\
  & \texttt{smacv2\_60\_units} & 60 & 18{,}752 \\
\midrule
MA-Craftax & \texttt{craftax-coop-3a} & 3 & 4{,}864 \\
\bottomrule
\end{tabular}
\end{table}

\begin{table}[H]
\centering
\caption{Step budgets for the compute scaling experiment (\texttt{con-31x31x100a}, $N=100$, 300\,s time budget) across population sizes $\lambda$.}
\label{tab:budgets_scaling}
\begin{tabular}{rr}
\toprule
$\lambda$ & Step budget \\
\midrule
4   & 1{,}524 \\
8   & 2{,}600 \\
16  & 5{,}264 \\
32  & 10{,}048 \\
64  & 21{,}120 \\
128 & 36{,}864 \\
256 & 68{,}448 \\
\bottomrule
\end{tabular}
\end{table}

\section{Hyperparameters}
\label{app:hyperparams}

\subsection{Sable Base Policy Training}

The \sable base policies are trained following \citet{mahjoub2024sable}. Table~\ref{tab:hparams_sable_default} lists the default hyperparameters shared across all tasks. Task-specific values are given in Table~\ref{tab:hparams_sable_tuned}.

Unlike \sable, we use a sinusoidal agent ID rather than a one-hot one. A one-hot ID has one dimension per agent, so its size grows with the team. A sinusoidal ID keeps a fixed size of \num{16} at any team size, so the same checkpoint can be deployed on larger teams.

\begin{table}[H]
\centering
\caption{Default \sable training hyperparameters, shared across all tasks \citep{mahjoub2024sable}.}
\label{tab:hparams_sable_default}
\begin{tabular}{lr}
\toprule
Parameter & Value \\
\midrule
Activation function          & GELU \\
Normalise advantage          & True \\
Value function coefficient   & 0.5 \\
Discount $\gamma$            & 0.99 \\
GAE $\lambda$                & 0.9 \\
Rollout length               & 128 \\
Agent ID encoding            & Sinusoidal, dimension 16 \\
\bottomrule
\end{tabular}
\end{table}

\begin{table}[H]
\centering
\caption{Tuned \sable hyperparameters for the tasks used in this paper. Values are obtained via 40-trial TPE Bayesian optimisation over the search spaces in \citet{mahjoub2024sable}.}
\label{tab:hparams_sable_tuned}
\begin{tabular}{lrrr}
\toprule
Parameter & \texttt{con-15x15x23a} & \texttt{smacv2\_10\_units} & \texttt{craftax-coop-3a}$^{\dagger}$ \\
\midrule
Learning rate               & $1\times10^{-3}$  & $2.5\times10^{-4}$ & $1\times10^{-3}$ \\
PPO epochs                  & 5                  & 10                 & 5 \\
Number of minibatches       & 4                  & 2                  & 4 \\
Entropy coefficient         & $1\times10^{-3}$  & $1\times10^{-3}$   & $1\times10^{-3}$ \\
Clipping $\epsilon$         & 0.05               & 0.1                & 0.05 \\
Max gradient norm           & 10.0               & 0.5                & 10.0 \\
Embedding dimension         & 128                & 64                 & 128 \\
Retention heads             & 4                  & 1                  & 4 \\
Retention blocks            & 1                  & 2                  & 1 \\
$\kappa$ scaling parameter  & 1.0                & 0.3                & 1.0 \\
\bottomrule
\multicolumn{4}{l}{$^{\dagger}$\small Parameters for MA-Craftax were manually selected and not subject to TPE tuning.}
\end{tabular}
\end{table}

\subsection{COMPASS Training}

To produce the \compass checkpoints, we use the exact same protocol as~\citet{chalumeau2025breaking}. Their training hyperparameters, which we reproduce in Table~\ref{tab:hparams_compass} for completeness, are identical across all base policies.

\begin{table}[H]
\centering
\caption{COMPASS training hyperparameters, identical across all base policies and environments.}
\label{tab:hparams_compass}
\begin{tabular}{lr}
\toprule
Parameter & Value \\
\midrule
Instance batch size         & 128 \\
Latent sample size          & 64 \\
Latent space dimension ($d$) & 16 \\
Latent amplifier            & 1 \\
Padding with random weights & True \\
Weight noise amplitude      & 0.01 \\
\bottomrule
\end{tabular}
\end{table}

\subsection{CMA-ES Inference}

Table~\ref{tab:hparams_cmaes} reports the \cmaes hyperparameters used at inference time for each population size $\lambda$. The number of elites used for weighted recombination is $\mu = \lambda / 2$ throughout. Our \cmaes implementation follows that of QDax~\citep{chalumeau2024qdax}. The initial step size and covariance matrix step size are fixed at 1.0 for all configurations. Not clipping the latent space at inference time lets the search reach unseen latents, which can suit out-of-distribution instances, but for \atlas it enlarges the space from $\mathbb{R}^d$ to $(\mathbb{R}^d)^G$ and makes the optimisation harder. We therefore clip sampled latents elementwise to $[-a, a]$, where $a$ is a hyperparameter.

\begin{table}[H]
\centering
\caption{CMA-ES hyperparameters by population size $\lambda$. All runs use a single Gaussian component and identical step size settings.}
\label{tab:hparams_cmaes}
\begin{tabular}{lrrrrrrr}
\toprule
Parameter & \multicolumn{7}{c}{$\lambda$} \\
\cmidrule(lr){2-8}
 & 4 & 8 & 16 & 32 & 64 & 128 & 256 \\
\midrule
Population size $\lambda$    & 4  & 8  & 16 & 32 & 64  & 128 & 256 \\
Elites $\mu$                 & 2  & 4  & 8  & 16 & 32  & 64  & 128 \\
Initial $\sigma_0$           & 1.0 & 1.0 & 1.0 & 1.0 & 1.0 & 1.0 & 1.0 \\
Covariance step size         & 1.0 & 1.0 & 1.0 & 1.0 & 1.0 & 1.0 & 1.0 \\
Number of components         & 1   & 1   & 1   & 1   & 1   & 1   & 1   \\
Latent clip $a$     & 1 & 1 & 1 & 1 & 1 & 1 & 1 \\
\bottomrule
\end{tabular}
\end{table}

\section{Per-Group CMA-ES Search Algorithm}
\label{app:algorithm}

We present the per-group search strategy in Algorithm~\ref{alg:per_group_search}.

\begin{algorithm}[H]
\caption{Per-Group \cmaes Search}
\label{alg:per_group_search}
\begin{algorithmic}[1]
\STATE \textbf{Input:} latent-conditioned policy $\pi_\theta(\cdot \mid o, z)$, instance $\rho$, time budget $T_{\max}$, compute capacity $B_{\max}$, reward function $R$, number of groups $G$
\STATE Randomly assign agents $\{1, \ldots, N\}$ into $G$ fixed groups; define $g(m)$ as the group of agent $m$
\STATE Initialize \cmaes over $z = (z^{(1)}, \ldots, z^{(G)}) \in (\mathbb{R}^d)^G$: mean $\mu \in \mathbb{R}^{G \times d}$, covariance $\Sigma$
\STATE Initialize best trajectory $\tau^* \gets \emptyset$, best score $R^* \gets -\infty$
\WHILE{elapsed time $< T_{\max}$}
    \STATE Sample $\{z_b\}_{b=1}^{B_{\max}} \sim \mathcal{N}(\mu, \Sigma)$ where $z_b = (z_b^{(1)}, \ldots, z_b^{(G)})$
    \FOR{each $z_b$ in parallel}
        \STATE Rollout $\tau_b \sim \pi_\theta(\cdot \mid o_m, z_b^{(g(m))})$ on $\rho$ \quad \COMMENT{agent $m$ uses $z_b^{(g(m))}$}
        \STATE $R_b \gets R(\tau_b)$
        \IF{$R_b > R^*$}
            \STATE $\tau^* \gets \tau_b$, $R^* \gets R_b$
        \ENDIF
    \ENDFOR
    \STATE Update $(\mu, \Sigma)$ using \cmaes with $\{(z_b, R_b)\}_{b=1}^{B_{\max}}$
\ENDWHILE
\STATE \textbf{return} $\tau^*$
\end{algorithmic}
\end{algorithm}

\section{Task Details}
\label{app:task_details}

We provide details on the three cooperative environments used in our evaluation.

\subsection{Connector}
\label{app:task_connector}

Connector \citep{bonnet2023jumanji} is a cooperative routing task inspired by printed circuit board (PCB) trace routing. $N$ agents are placed at randomly sampled initial positions on a 2D grid and must each reach a corresponding randomly sampled goal position, tracing a path as they move. Crucially, once a cell is occupied by an agent's path it becomes permanently blocked, so agents must plan ahead to avoid creating dead ends for one another. The optimal joint strategy therefore requires agents to reason about the order in which they approach their targets and the paths they leave behind.

\paragraph{Observations.} Each agent receives a partial, egocentric view of the grid centred on its current position, together with its absolute $(x,y)$ coordinates and the absolute $(x,y)$ coordinates of its goal.

\paragraph{Actions.} Agents choose among four cardinal directions at each timestep; stepping onto a blocked cell is a no-op.

\paragraph{Rewards.} A small penalty of $-0.03$ is applied every timestep to encourage efficiency, and a reward of $+1$ is awarded when an agent successfully reaches its goal. The episode terminates when all agents have connected or the time limit is reached.

\paragraph{Evaluation scenarios.} We use the standard \texttt{con-15x15x23a} checkpoint from \citet{chalumeau2025breaking} ($N=23$ agents on a $15\!\times\!15$ grid). Out-of-distribution generalisation is evaluated by deploying the $N=23$ checkpoint on grids scaled to accommodate $N\in\{30,50,70,100,150,200\}$ agents, far exceeding the training distribution.

\subsection{SMAX}
\label{app:task_smax}
SMAX~\citep{rutherford2024jaxmarl} is a JAX-based reimplementation of StarCraft Multi-Agent Challenge v2 (SMACv2)~\citep{ellis2023smacv2}, providing fast, parallelisable simulation of partially observable tactical combat. Each episode pits a team of allied units against a fixed enemy team; the goal is to defeat all enemies while minimising allied losses.

\paragraph{Randomisation.} Following SMACv2, both the composition of the allied team (unit types are sampled from a fixed pool per scenario) and the starting positions of all units are randomised at the beginning of every episode. This prevents agents from memorising fixed opening strategies and forces genuine generalisation across diverse encounter configurations.

\paragraph{Observations.} Each agent observes its own unit attributes (health, weapon cooldown, unit type) and the attributes of all allies and enemies within its sight range, encoded as a flat feature vector.

\paragraph{Actions.} Agents may move in four directions, attack any enemy within range, or take a no-op action. Actions targeting out-of-range enemies are masked.

\paragraph{Rewards.} A positive reward is granted for each point of damage dealt and for each enemy unit killed; an additional bonus is awarded for winning the episode (eliminating the full enemy team).

\paragraph{Evaluation scenarios.} We evaluate on the scenario with 10 allied units. Using the COMPASS checkpoint trained at $N=10$, we test out-of-distribution at larger team sizes. Performance is measured by win rate over 128 independent seeds.

\subsection{Multi-Agent Craftax}
\label{app:task_craftax}

Multi-Agent Craftax \citep{omari2025multiagentcraftaxbenchmarkingopenended} is a procedurally generated cooperative survival benchmark built on top of the Craftax environment. Agents must explore a randomly generated world, gather resources, craft progressively advanced tools, and descend through nine increasingly difficult dungeon floors. The environment demands long-horizon planning, specialised role coordination, and generalisation across diverse world configurations.

\paragraph{Agent roles.} We use the \emph{Craftax-Coop} configuration with $N=3$ agents, each assigned a distinct specialisation. The \textbf{Miner} collects advanced materials (stone and ores) and crafts pickaxes and torches required for dungeon exploration. The \textbf{Forager} is responsible for sustenance: it gathers food and water, hunts passive mobs, and carries increased storage capacity for consumables. The \textbf{Warrior} focuses on combat, dealing double base damage and being the only role capable of crafting advanced weapons (stone swords and above).

\paragraph{Observations.} Each agent observes only its local surroundings and its own inventory state, giving the environment a partial observability structure. In the symbolic setting, each agent's observation has dimension 8728. Agents do not have direct access to the observations or inventories of their teammates.

\paragraph{Actions.} Agents choose from 53 discrete actions drawn from the base Craftax action set, extended with \textsc{request} and \textsc{give} primitives for resource trading. A requesting agent broadcasts its need; any teammate within the episode can fulfil the request within 10 timesteps. Dead agents issue no-ops and can be revived by teammates.

\paragraph{Rewards.} A shared reward is granted the first time any agent completes each achievement in an episode. All agents receive this reward regardless of which one triggered it, incentivising cooperation over individual specialisation. Role-specific achievements (e.g., crafting a stone pickaxe) are only accessible to the designated role, making cross-agent coordination mandatory for full score.

\paragraph{Survival mechanics.} Health decreases when agents fail to maintain food, water, and rest levels, or when they take damage from hostile enemies. An episode ends only when all agents have been killed. Friendly-fire is possible and dead agents can be revived using the general-purpose action.

\paragraph{Evaluation.} We evaluate on the Craftax-Coop scenario at $N=3$ agents, reporting normalised maximum return (best trajectory reward within the inference budget, normalised by the episode horizon) averaged over 128 seeds.

\section{State space exploration}
\label{app:state space exploration}
\subsection{Convex hull}
\begin{figure}[h]
    \centering
    \includegraphics[width=0.8\textwidth]{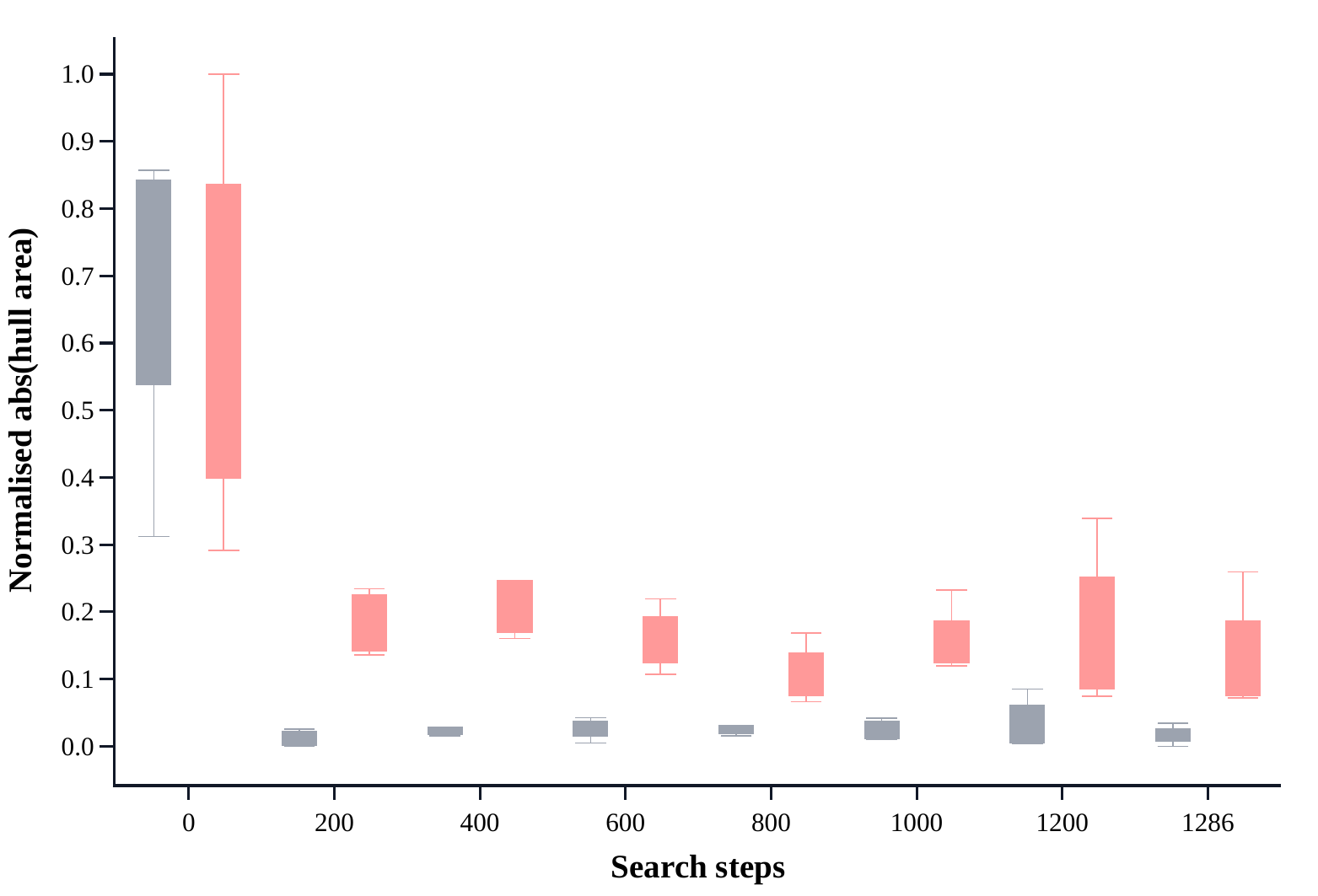}
    \caption{\textbf{State space coverage over search.} Convex hull area of visited states in the projected space, normalized by full area at step 0. \compass (grey) rapidly contracts to a narrow region, while \atlas with $G=4$ (salmon pink) maintains broader state coverage throughout optimization. The expanded latent space $\mathcal{Z}^G$ enables discovery of strategies that reach a wider range of environmental states. Boxes show median and IQR across environment instances; whiskers extend to min/max.}
    \label{fig:convex_hull}
\end{figure}

We measure the convex hull area of visited states over the course of the search. For each search step, we collect all states visited during policy rollouts, project them into 2D space using PCA on state features, and compute the convex hull of these projected states. The area is normalized by the initial hull area at step 0. Fig.~\ref{fig:convex_hull} shows the normalized convex hull area across search steps for \compass ($G=1$, grey) and \atlas with $G=4$ (salmon pink), aggregated across environment instances.

\subsection{Search trajectory visualization}
\begin{figure}[H]
    \centering
    \includegraphics[width=\textwidth]{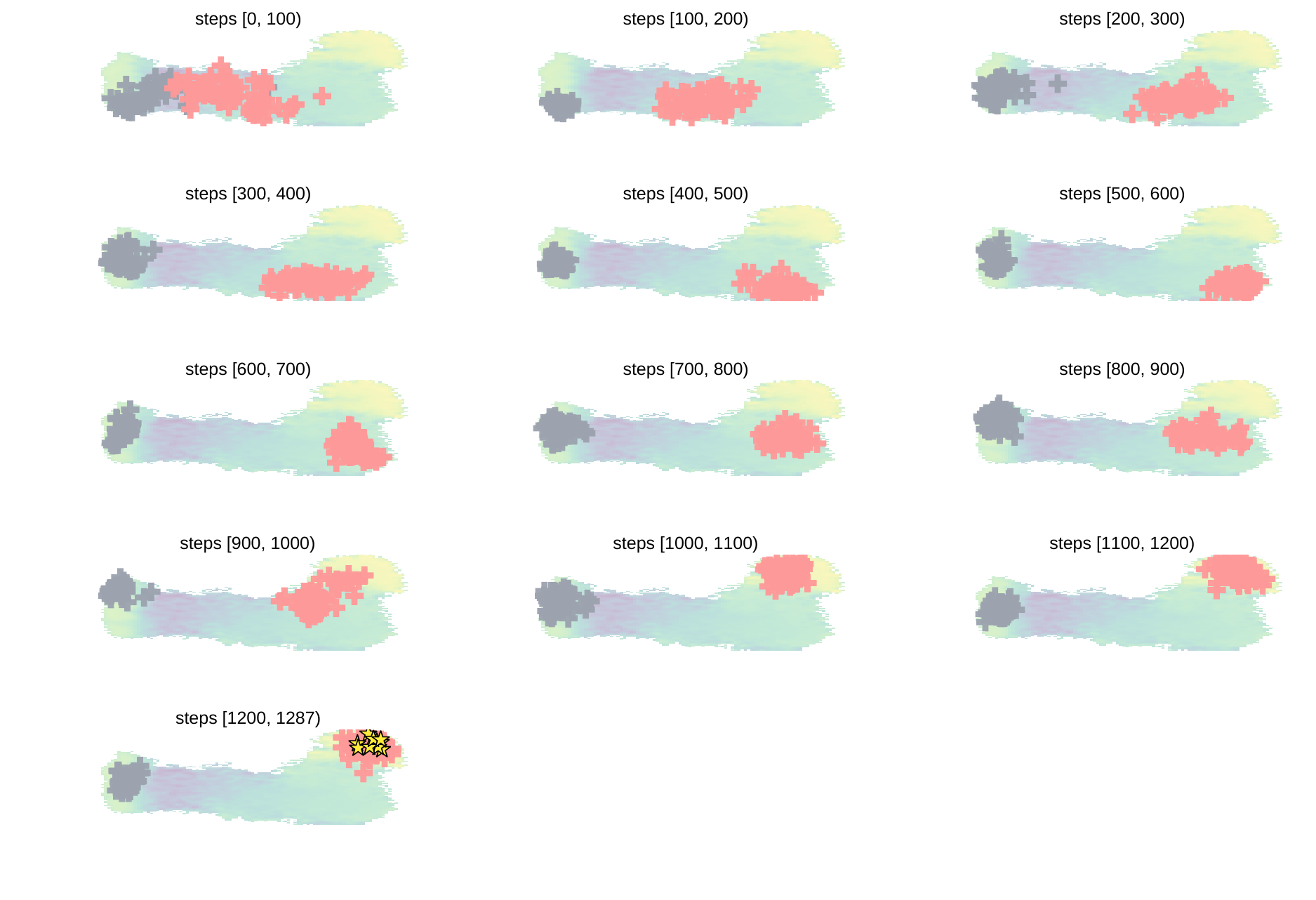}
    \caption{\textbf{State space exploration across time windows.} Visited states broken down across 100-step windows. Both methods start with overlapping exploration, but \compass (grey) contracts to a tight cluster while \atlas with $G=4$ (salmon pink) continues exploring different strategies across distinct state space regions throughout the search.}
    \label{fig:state_exploration_per_step}
\end{figure}

To visualize how state space exploration evolves over time, we show all visited states from a single environment instance, projected using the same PCA embedding. Fig.~\ref{fig:state_exploration_per_step} breaks down the exploration across temporal windows, showing how the visited state distribution shifts as the search progresses.

\section{Results with error bars}
\label{app:error_bars}

This section reports every value plotted in Fig.~\ref{fig:connector-id} together with its interval. Each cell is the mean over the same \num{128} seeds, and each interval is a \num{95}\% bootstrap interval of that mean over those seeds, computed with the stratified bootstrap of \citet{agarwal2021precipice}. Episode return is reported for every environment, including SMAX, where the win rate is binary and noisy near its floor. \atlas is at $G=N$ throughout and \textbf{bold} marks the best method in each row. Tab.~\ref{tab:figure4_error_bar} reports the main results, Tab.~\ref{tab:ood_connector_scaling} the out-of-distribution Connector scaling and Tab.~\ref{tab:compute_scaling} the compute scaling experiment.

\begin{table}[H]
\centering
\small
\caption{Mean return with 95\% bootstrap CI ($\lambda=64$ attempts). \textbf{Bold} = highest mean in row.}
\label{tab:figure4_error_bar}
\begin{tabular}{llcccc}
\toprule
Environment & Task & $N$ & In-dist & COMPASS & ATLAS ($G=N$) \\
\midrule
  \multirow{3}{*}{Connector} & \texttt{con-15x15x23a} & 23 & yes & 0.8427 (0.8378, 0.8472) & \textbf{0.8459} (0.8420, 0.8495) \\
   & \texttt{con-31x31x100a} & 100 & no & 0.6901 (0.6809, 0.6991) & \textbf{0.8163} (0.8126, 0.8199) \\
   & \texttt{con-44x44x200a} & 200 & no & 0.4672 (0.4581, 0.4768) & \textbf{0.6799} (0.6740, 0.6860) \\
\midrule
  \multirow{6}{*}{SMAX} & \texttt{smacv2\_10\_units} & 10 & yes & 1.8953 (1.8335, 1.9510) & \textbf{1.9508} (1.9037, 1.9900) \\
   & \texttt{smacv2\_20\_units} & 20 & no & 0.7561 (0.6422, 0.8767) & \textbf{0.7964} (0.6858, 0.9127) \\
   & \texttt{smacv2\_30\_units} & 30 & no & 0.4602 (0.3988, 0.5308) & \textbf{0.6286} (0.5350, 0.7298) \\
   & \texttt{smacv2\_40\_units} & 40 & no & 0.4224 (0.3476, 0.5058) & \textbf{0.5507} (0.4514, 0.6591) \\
   & \texttt{smacv2\_50\_units} & 50 & no & 0.4406 (0.3692, 0.5190) & \textbf{0.5601} (0.4711, 0.6563) \\
   & \texttt{smacv2\_60\_units} & 60 & no & 0.4475 (0.3791, 0.5222) & \textbf{0.5711} (0.4823, 0.6670) \\
\midrule
  \multirow{1}{*}{MA-Craftax} & \texttt{craftax\_coop\_symbolic\_3ag} & 3 & yes & 67.3859 (63.8701, 70.6594) & \textbf{69.0656} (65.5500, 72.3313) \\
\bottomrule
\end{tabular}
\end{table}

\begin{table}[H]
\centering
\small
\caption{Mean return with 95\% bootstrap CI for the OOD Connector scaling experiment ($\lambda=64$, $N=23$ checkpoint). Bold = best in column. The first $G>N$ entry is shown; remaining omitted~(/). }
\label{tab:ood_connector_scaling}
\begin{tabular}{c|ccccc}
\toprule
\textbf{$G$} & \textbf{\texttt{con-17x17x30a}} & \textbf{\texttt{con-22x22x50a}} & \textbf{\texttt{con-24x24x70a}} & \textbf{\texttt{con-38x38x150a}} & \textbf{\texttt{con-44x44x200a}} \\
\midrule
$G=1$   & $0.8374_{(0.8328,0.8418)}$ & $0.8076_{(0.8020,0.8130)}$ & $0.8109_{(0.8046,0.8169)}$ & $0.5753_{(0.5653,0.5857)}$ & $0.4672_{(0.4581,0.4768)}$ \\
$G=4$   & $0.8432_{(0.8398,0.8464)}$ & $0.8264_{(0.8218,0.8306)}$ & $0.8417_{(0.8380,0.8454)}$ & $0.6448_{(0.6362,0.6532)}$ & $0.5408_{(0.5334,0.5484)}$ \\
$G=8$   & $0.8426_{(0.8393,0.8458)}$ & $0.8308_{(0.8269,0.8346)}$ & $0.8469_{(0.8434,0.8503)}$ & $0.7053_{(0.6992,0.7113)}$ & $0.5914_{(0.5848,0.5979)}$ \\
$G=16$  & $\mathbf{0.8441}_{(0.8411,0.8471)}$ & $0.8343_{(0.8307,0.8376)}$ & $0.8506_{(0.8472,0.8538)}$ & $0.7402_{(0.7340,0.7463)}$ & $0.6163_{(0.6103,0.6224)}$ \\
$G=32$  & $0.8430_{(0.8397,0.8462)}$ & $\mathbf{0.8344}_{(0.8309,0.8377)}$ & $0.8506_{(0.8474,0.8537)}$ & $0.7554_{(0.7500,0.7606)}$ & $0.6244_{(0.6179,0.6310)}$ \\
$G=64$  & / & $0.8327_{(0.8291,0.8361)}$ & $0.8509_{(0.8478,0.8540)}$ & $0.7637_{(0.7586,0.7685)}$ & $0.6425_{(0.6361,0.6490)}$ \\
$G=128$ & / & / & $\mathbf{0.8522}_{(0.8494,0.8549)}$ & $0.7726_{(0.7675,0.7774)}$ & $0.6648_{(0.6583,0.6715)}$ \\
$G=256$ & / & / & / & $\mathbf{0.7748}_{(0.7701,0.7793)}$ & $\mathbf{0.6799}_{(0.6736,0.6859)}$ \\
\bottomrule
\end{tabular}
\end{table}

\begin{table}[H]
\centering
\small
\caption{Mean return with 95\% bootstrap CI for the compute scaling experiment (\texttt{con-31x31x100a}, $N=100$, $N=23$ checkpoint) across population sizes $\lambda$ and group counts $G$. Bold = best in row.}
\label{tab:compute_scaling}
\begin{tabular}{c|ccccc}
\toprule
\textbf{$\lambda$} & \textbf{$G=1$} & \textbf{$G=10$} & \textbf{$G=25$} & \textbf{$G=50$} & \textbf{$G=100$} \\
\midrule
$4$   & $\mathbf{0.6496}_{(0.6396,0.6596)}$ & $0.6188_{(0.6092,0.6284)}$ & $0.5967_{(0.5866,0.6069)}$ & $0.5971_{(0.5866,0.6074)}$ & $0.5876_{(0.5773,0.5980)}$ \\
$8$   & $0.6774_{(0.6664,0.6879)}$ & $\mathbf{0.7031}_{(0.6942,0.7122)}$ & $0.6979_{(0.6889,0.7069)}$ & $0.6967_{(0.6876,0.7055)}$ & $0.6905_{(0.6810,0.6997)}$ \\
$16$  & $0.6946_{(0.6855,0.7035)}$ & $0.7619_{(0.7557,0.7679)}$ & $0.7715_{(0.7647,0.7783)}$ & $\mathbf{0.7772}_{(0.7710,0.7833)}$ & $0.7768_{(0.7704,0.7831)}$ \\
$32$  & $0.7010_{(0.6923,0.7096)}$ & $0.7807_{(0.7749,0.7864)}$ & $0.7942_{(0.7889,0.7995)}$ & $0.8007_{(0.7962,0.8051)}$ & $\mathbf{0.8066}_{(0.8020,0.8111)}$ \\
$64$  & $0.6901_{(0.6809,0.6991)}$ & $0.7892_{(0.7837,0.7945)}$ & $0.8072_{(0.8026,0.8118)}$ & $0.8111_{(0.8068,0.8153)}$ & $\mathbf{0.8163}_{(0.8126,0.8199)}$ \\
$128$ & $0.6873_{(0.6787,0.6959)}$ & $0.7969_{(0.7921,0.8017)}$ & $0.8130_{(0.8089,0.8171)}$ & $0.8200_{(0.8161,0.8239)}$ & $\mathbf{0.8232}_{(0.8195,0.8267)}$ \\
$256$ & $0.6907_{(0.6825,0.6992)}$ & $0.7901_{(0.7848,0.7954)}$ & $0.8169_{(0.8128,0.8210)}$ & $0.8241_{(0.8206,0.8275)}$ & $\mathbf{0.8270}_{(0.8237,0.8301)}$ \\
\bottomrule
\end{tabular}
\end{table}

\section{Additional baselines}
\label{app:additional_baselines}

\subsection{Do per-agent latents help without search?}
\label{app:baseline-random-latent}

\atlas differs from \compass in two ways: each agent carries its own latent, and those latents are searched jointly. One natural baseline follows from suspecting that the per-agent latents merely inject diversity and improve exploration. If that were so, drawing the latents at random would be enough, and the search would add little.

We test this by skipping the search entirely at two group counts, independent per-agent sampling ($G=N$) and random group-specific assignment ($G=N/2$), leaving everything else unchanged, including the checkpoint, the number of evaluation seeds and the evaluation protocol. Random per-agent latents do not close the gap (Tab.~\ref{tab:ablation-random-latent}). At Connector $N\!=\!200$ they reach $0.362$ and $0.363$ against $0.467$ for \compass and $0.680$ for \atlas. On SMAX they track \compass in distribution and fall below it out of distribution, while \atlas leads at every scale. Having per-agent latents is therefore not enough on its own. The search is necessary to explore the expanded space efficiently and find better strategies.

\begin{table}[H]
\centering
\caption{Random per-agent latents without search, against \compass and \atlas, over the \num{128} seeds. All values are episode return with a \num{95}\% bootstrap interval, and the random variants sample their latents instead of searching them. This shows that the expanded space has structure that search can exploit.}
\label{tab:ablation-random-latent}
\small\setlength{\tabcolsep}{4pt}
\begin{tabular}{lrrrr}
\toprule
Scenario & Random $G\!=\!N/2$ & Random $G\!=\!N$ & \compass ($G\!=\!1$) & \atlas ($G\!=\!N$) \\
\midrule
SMAX, 10 units & 1.892 \tiny(1.829, 1.947) & 1.874 \tiny(1.808, 1.933) & 1.895 \tiny(1.834, 1.951) & \textbf{1.951 \tiny(1.902, 1.990)} \\
SMAX, 20 units & 0.714 \tiny(0.602, 0.833) & 0.721 \tiny(0.608, 0.841) & 0.756 \tiny(0.641, 0.879) & \textbf{0.796 \tiny(0.685, 0.915)} \\
SMAX, 30 units & 0.441 \tiny(0.380, 0.510) & 0.433 \tiny(0.377, 0.498) & 0.460 \tiny(0.400, 0.530) & \textbf{0.629 \tiny(0.534, 0.728)} \\
\midrule
Connector, $N\!=\!23$ & 0.839 \tiny(.833, .843) & 0.840 \tiny(.835, .843) & 0.843 \tiny(.837, .847) & \textbf{0.846} \tiny(.842, .849) \\
Connector, $N\!=\!100$ & 0.642 \tiny(.632, .650) & 0.639 \tiny(.629, .647) & 0.690 \tiny(.680, .699) & \textbf{0.816} \tiny(.812, .819) \\
Connector, $N\!=\!200$ & 0.362 \tiny(.353, .370) & 0.363 \tiny(.354, .371) & 0.467 \tiny(.458, .476) & \textbf{0.680} \tiny(.674, .686) \\
\midrule
Craftax, $N\!=\!3$ & n/a & 66.72 \tiny(63.28, 69.94) & 67.39 \tiny(63.87, 70.66) & \textbf{69.07} \tiny(65.55, 72.33) \\
\bottomrule
\end{tabular}
\end{table}

\subsection{How do these results compare with standard MARL baselines?}
\label{app:baseline-marl}

The comparisons above are all between inference-time search methods, which share a pre-trained policy and differ only in what happens at deployment. To place them on a scale that is familiar to readers of the MARL literature, we also report the zero-shot performance of three widely used cooperative MARL algorithms, Sable~\citep{mahjoub2024sable}, MAPPO~\citep{yu2022mappo} and IPPO~\citep{dewitt2020independentlearningneedstarcraft}, under the same evaluation protocol.

In distribution, \atlas improves on the best of the three baselines by $14\%$ at Connector $N\!=\!23$ and by $17\%$ on SMAX at \num{10} units (Tab.~\ref{tab:ablation-marl-baselines}). Out of distribution the margin widens, and \mappo and \ippo collapse: above \num{10} units on SMAX they reach at most $0.25$ return, and at the largest Connector team of $N\!=\!200$ they return negative scores. \sable degrades more gracefully but still falls well behind, and \atlas improves on it by $80\%$ on average across the out-of-distribution scenarios and by $138\%$ at the largest team.

\begin{table}[H]
\centering
\caption{Zero-shot MARL baselines against inference-time search, over the \num{128} evaluation instances, same checkpoints and same protocol throughout. Every environment is reported as episode return with a \num{95}\% bootstrap interval.}
\label{tab:ablation-marl-baselines}
\resizebox{\textwidth}{!}{%
\begin{tabular}{llrrrrr}
\toprule
Env & $N$ & Sable & MAPPO & IPPO & \compass ($G\!=\!1$) & \atlas ($G\!=\!N$) \\
\midrule
\multirow{6}{*}{SMAX}
 & 10 & 1.113 \tiny(0.998, 1.228) & 1.665 \tiny(1.567, 1.759) & 1.294 \tiny(1.183, 1.406) & 1.895 \tiny(1.834, 1.951) & \textbf{1.951 \tiny(1.902, 1.990)} \\
 & 20 & 0.403 \tiny(0.351, 0.461) & 0.254 \tiny(0.225, 0.286) & 0.226 \tiny(0.197, 0.256) & 0.756 \tiny(0.641, 0.879) & \textbf{0.796 \tiny(0.685, 0.915)} \\
 & 30 & 0.382 \tiny(0.333, 0.435) & 0.198 \tiny(0.178, 0.221) & 0.201 \tiny(0.175, 0.230) & 0.460 \tiny(0.400, 0.530) & \textbf{0.629 \tiny(0.534, 0.728)} \\
 & 40 & 0.348 \tiny(0.301, 0.396) & 0.157 \tiny(0.141, 0.173) & 0.177 \tiny(0.156, 0.200) & 0.422 \tiny(0.348, 0.505) & \textbf{0.551 \tiny(0.450, 0.658)} \\
 & 50 & 0.330 \tiny(0.290, 0.372) & 0.158 \tiny(0.143, 0.174) & 0.197 \tiny(0.174, 0.221) & 0.441 \tiny(0.368, 0.519) & \textbf{0.560 \tiny(0.470, 0.658)} \\
 & 60 & 0.309 \tiny(0.271, 0.350) & 0.146 \tiny(0.133, 0.161) & 0.247 \tiny(0.217, 0.279) & 0.448 \tiny(0.380, 0.522) & \textbf{0.571 \tiny(0.480, 0.667)} \\
\midrule
\multirow{3}{*}{Connector}
 & 23  & 0.740 \tiny(.727, .753) & 0.600 \tiny(.577, .621) & 0.624 \tiny(.603, .644) & 0.843 \tiny(.838, .847) & \textbf{0.846} \tiny(.842, .850) \\
 & 100 & 0.556 \tiny(.540, .571) & 0.091 \tiny(.054, .125) & 0.115 \tiny(.081, .146) & 0.690 \tiny(.681, .699) & \textbf{0.816} \tiny(.813, .820) \\
 & 200 & 0.286 \tiny(.270, .302) & $-0.480$ \tiny($-.584$, $-.380$) & $-0.253$ \tiny($-.336$, $-.179$) & 0.467 \tiny(.458, .477) & \textbf{0.680} \tiny(.674, .686) \\
\bottomrule
\end{tabular}}
\end{table}

\section{Does a larger search space explain ATLAS's gains?}
\label{app:ablation-space}

\begin{figure}[H]
\centering
\includegraphics[width=0.48\textwidth]{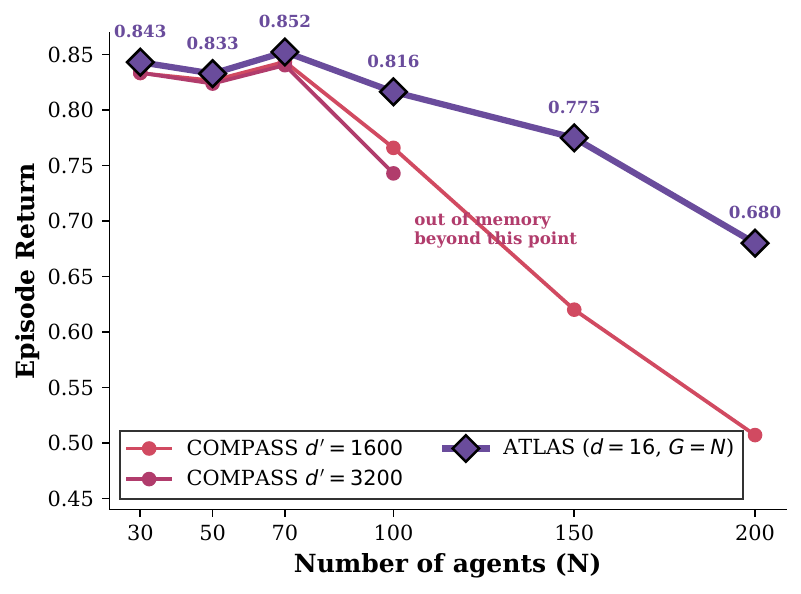}
\caption{\textbf{A larger shared latent does not recover \atlas.} \compass retrained at the dimensions \atlas searches, evaluated out of distribution on Connector with the $N=23$ checkpoint.}
\label{fig:ablation-ld}
\end{figure}

The gains of \atlas do not come from searching a larger space.
 We tried to match \atlas's search space by increasing the dimension of the shared latent, retraining \compass with the dimensions \atlas searches, $d' \in \{64, 800, 1600, 3200\}$, and evaluating out of distribution on Connector with the $N=23$ checkpoint. It is worse (Tab.~\ref{tab:ablation_ld}, Fig.~\ref{fig:ablation-ld}), and as the number of agents increases, the dimension needed to match \atlas's expanded space runs out of memory, at $N\geq\num{150}$ for $d'=\num{3200}$.

\begin{table}[H]
\centering
\small
\caption{Enlarging the latent space to match \atlas's expanded space degrades \compass, and runs out of memory as the team grows.}
\label{tab:ablation_ld}
\setlength{\tabcolsep}{3pt}
\begin{tabular}{crrrrr}
\toprule
$N$ & $d'=64$ & $d'=800$ & $d'=1600$ & $d'=3200$ & \atlas ($d\!=\!16$, $G\!=\!N$) \\
\midrule
30 & 0.8424 \tiny(.839, .846) & 0.8397 \tiny(.836, .844) & 0.8332 \tiny(.828, .838) & 0.8335 \tiny(.829, .838) & \textbf{0.8430} \tiny(.840, .846) \\
50 & 0.8270 \tiny(.823, .831) & 0.8318 \tiny(.828, .836) & 0.8264 \tiny(.822, .831) & 0.8237 \tiny(.819, .828) & \textbf{0.8327} \tiny(.829, .836) \\
70 & 0.8417 \tiny(.838, .846) & 0.8477 \tiny(.844, .851) & 0.8434 \tiny(.840, .847) & 0.8403 \tiny(.836, .844) & \textbf{0.8522} \tiny(.849, .855) \\
100 & 0.7753 \tiny(.769, .782) & 0.7871 \tiny(.782, .792) & 0.7658 \tiny(.760, .772) & 0.7428 \tiny(.736, .749) & \textbf{0.8163} \tiny(.813, .820) \\
150 & 0.6724 \tiny(.665, .680) & 0.6571 \tiny(.651, .664) & 0.6200 \tiny(.614, .627) & OOM & \textbf{0.7748} \tiny(.770, .779) \\
200 & 0.5602 \tiny(.553, .567) & 0.5360 \tiny(.530, .542) & 0.5070 \tiny(.501, .513) & OOM & \textbf{0.6799} \tiny(.674, .686) \\
\bottomrule
\end{tabular}
\end{table}

\section{Does a more diverse search over $\mathcal{Z}$ close the gap?}
\label{app:ablation-diversity}

Per-agent search also makes the search itself more diverse, as seen in Sec.~\ref{sec:analysis}, so one might ask whether diversity within the shared space $\mathcal{Z}$ is what matters, rather than the expanded space $\mathcal{Z}^G$.
\begin{wrapfigure}{r}{0.48\textwidth}
    \vspace{-1.5\baselineskip}
    \centering
    \includegraphics[width=\linewidth]{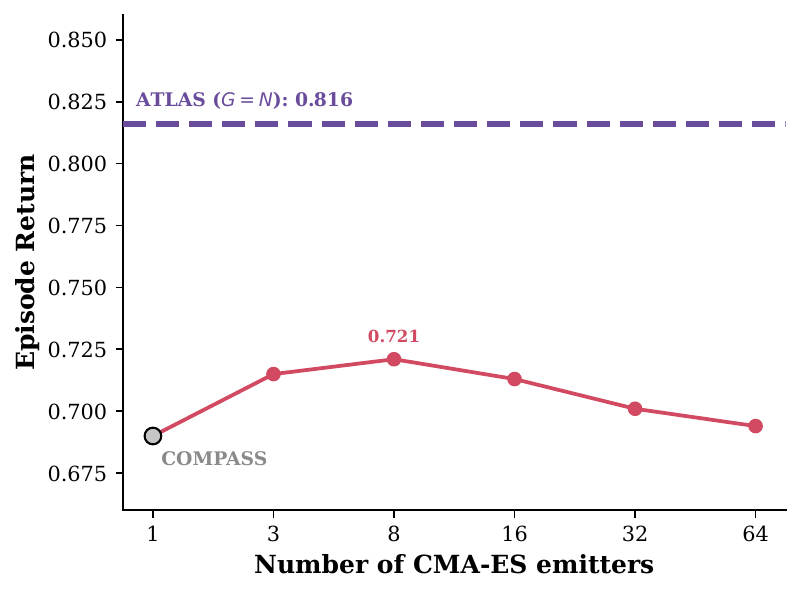}
    \caption{\textbf{A pool of diverse \cmaes emitters never reaches \atlas.}}
    \label{fig:ablation-emitters}
    \vspace{-1.8\baselineskip}
\end{wrapfigure}

A shared latent search can be diversified without touching the policy, by running a pool of \cmaes emitters over $\mathcal{Z}$ and splitting the same inference budget between them. Tab.~\ref{tab:ablation-emitters} and Fig.~\ref{fig:ablation-emitters} sweep the pool size. Diversity does help, lifting \compass from $0.690$ to $0.721$, and the pool peaks at eight emitters: beyond that, a fixed budget divided among more emitters leaves each too few generations, and performance falls back towards the single-emitter baseline. The best pool recovers roughly a quarter of the gap to \atlas. Diversity in $\mathcal{Z}$ is therefore worth something, but it is not what per-agent search provides: the remaining gap comes from the expressivity of $\mathcal{Z}^G$, which no reallocation of the budget within $\mathcal{Z}$ can reach.

\begin{table}[H]
\centering
\caption{A pool of \cmaes emitters over the shared latent space, at the total budget of Sec.~\ref{sec:experiments} (Connector $N\!=\!100$ out-of-distribution, $N\!=\!23$ checkpoint, \num{128} seeds). Diversity in $\mathcal{Z}$ helps but saturates well below per-agent search.}
\label{tab:ablation-emitters}
\begin{tabular}{lccccccc}
\toprule
Emitters & 1 (\compass) & 3 & 8 & 16 & 32 & 64 & \atlas ($G\!=\!N$) \\
\midrule
Return & 0.690 & 0.715 & \textbf{0.721} & 0.713 & 0.701 & 0.694 & \textbf{0.816} \\
\bottomrule
\end{tabular}
\end{table}

\section{Does the choice of optimiser matter?}
\label{app:ablation-optimiser}

\begin{wrapfigure}{r}{0.48\textwidth}
    \vspace{-1.5\baselineskip}
    \centering
    \includegraphics[width=\linewidth]{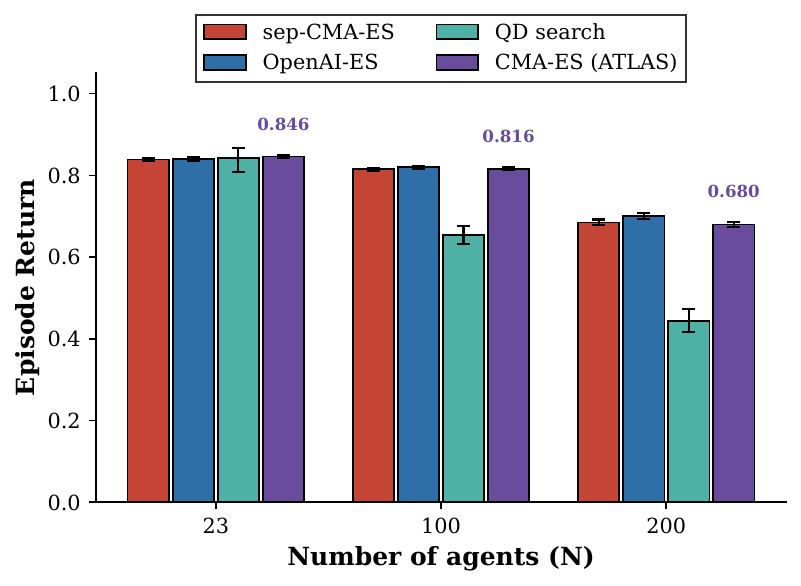}
    \caption{\textbf{The result does not depend on the optimiser.}}
    \label{fig:ablation-optimiser}
    \vspace{-1.8\baselineskip}
\end{wrapfigure}

We tested three additional search methods and found that they perform on par with, or worse than, \cmaes on this benchmark. More precisely, those which concentrate the budget on a single best joint policy all behave alike over the per-agent latents, whereas quality-diversity search, which spreads the same budget across many behaviours, falls behind. The three concentrating methods are OpenAI-ES~\citep{salimans2017evolution}, the scalable natural-evolution-strategy variant, sep-\cmaes~\citep{ros2008simple}, which keeps a diagonal covariance instead of a full one, and full \cmaes, the one we use following \compass. The fourth is quality-diversity search (QD), reported alongside them in Tab.~\ref{tab:ablation-optimiser} and Fig.~\ref{fig:ablation-optimiser}, whose archive follows the MAP-Elites repertoire of QDax~\citep{chalumeau2024qdax}.

On Connector we repeat the search at $G=N$. All four use $\sigma_0 = 1$, the same budget and the same \num{128} seeds, so no optimiser receives a hand-tuned advantage. Note that $\sigma_0$ does not play the same role in each: the \cmaes variants adapt it, whereas OpenAI-ES holds it fixed and moves its mean by a separate learning rate. We swept that learning rate over two orders of magnitude and it does not change the outcome.

sep-\cmaes and OpenAI-ES track full \cmaes closely, except at \num{200} agents where OpenAI-ES is slightly ahead, so the result does not depend on the optimiser.

Quality-diversity is the exception: it keeps pace at the training scale ($0.843$ at $N=23$) but loses at larger ones, reaching $0.443$ at $N=200$ where the concentrating methods reach $0.68$ to $0.70$. This is expected because quality-diversity optimises a different objective: it maintains an archive of behaviourally diverse elites rather than searching for the single best joint policy, so budget spent maintaining diversity is not spent maximising return. A focused ES is therefore more sample-efficient at the single-best-solution goal we care about.

\begin{table}[H]
\centering
\caption{Search at $G=N$ on Connector under four optimisers: mean return with a \num{95}\% bootstrap interval over the \num{128} seeds. The three concentrating optimisers agree everywhere except $N=200$.}
\label{tab:ablation-optimiser}
\small
\begin{tabular}{lcccc}
\toprule
$N$ & \cmaes (\atlas) & sep-\cmaes & OpenAI-ES & QD search \\
\midrule
23 & 0.846 \tiny(0.842, 0.850) & 0.839 \tiny(0.835, 0.843) & 0.840 \tiny(0.836, 0.844) & 0.843 \tiny(0.809, 0.868) \\
100 & 0.816 \tiny(0.813, 0.820) & 0.815 \tiny(0.810, 0.819) & 0.820 \tiny(0.816, 0.823) & 0.654 \tiny(0.632, 0.677) \\
200 & 0.680 \tiny(0.674, 0.686) & 0.685 \tiny(0.678, 0.692) & \textbf{0.701} \tiny(0.694, 0.708) & 0.443 \tiny(0.416, 0.474) \\
\bottomrule
\end{tabular}
\end{table}

\section{Is per-agent search effectively free?}
\label{app:ablation-compute}

\begin{figure}[h]
\centering
\includegraphics[width=0.98\textwidth]{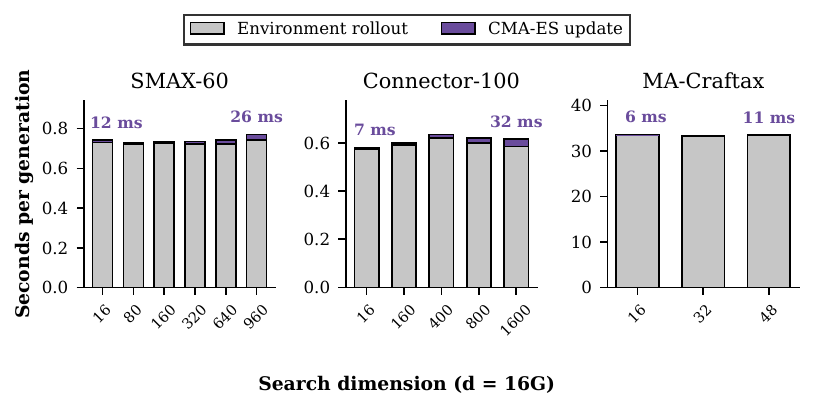}
\caption{\textbf{Per-agent search costs no measurable wall-clock.} Each bar is one search generation on a single instance, split into the environment rollout and the \cmaes update, as the search dimension $d=16G$ grows from $G=1$ to $G=N$. The rollout dominates in every environment and the \cmaes update never exceeds \SI{35}{\milli\second}.}
\label{fig:ablation-compute}
\end{figure}

\begin{figure}[H]
\centering
\includegraphics[width=0.48\textwidth]{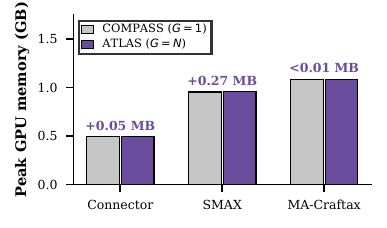}
\caption{\textbf{Per-agent search costs no measurable deployment memory.} Peak GPU memory over a single evaluation instance, \compass ($G=1$) against \atlas ($G=N$).}
\label{fig:ablation-memory}
\end{figure}

Per-agent search expands the space at negligible wall-clock and memory cost. The \cmaes overhead is negligible and stays negligible as $G$ grows: per search generation the environment rollout dominates, at least $94.5\%$ of the per-generation wall-clock and flat in $G$, while the \cmaes cost grows only sublinearly and never exceeds \SI{35}{\milli\second} even at $d=1600$ ($G=100$), as shown in Tab.~\ref{tab:ablation-compute} and Fig.~\ref{fig:ablation-compute}. Per-agent search also adds essentially no deployment memory: peak GPU is around \SI{1}{\giga\byte}, commodity or laptop class, and differs by under \SI{0.3}{\mega\byte} between \compass ($G=1$) and \atlas ($G=N$), as shown in Tab.~\ref{tab:ablation-memory} and Fig.~\ref{fig:ablation-memory}, negligible against the \SI{1}{\giga\byte} dominated by the policy network and the rollout.

\begin{table}[H]
\centering
\caption{Per-generation wall-clock split against search dimension $d = 16G$, single instance. The environment rollout dominates and is flat in $G$; the \cmaes update stays a small fraction of a second across a hundredfold increase in $d$.}
\label{tab:ablation-compute}
\begin{tabular}{lcccc}
\toprule
Task & $d = 16G$ & Rollout (s) & \cmaes (s) & Total (s) \\
\midrule
SMAX-60 & 16 & 0.730 & 0.012 & 0.742 \\
SMAX-60 & 80 & 0.722 & 0.007 & 0.729 \\
SMAX-60 & 160 & 0.729 & 0.006 & 0.735 \\
SMAX-60 & 320 & 0.721 & 0.015 & 0.736 \\
SMAX-60 & 640 & 0.723 & 0.020 & 0.743 \\
SMAX-60 & 960 & 0.744 & 0.026 & 0.770 \\
\midrule
Connector-100 & 16 & 0.574 & 0.007 & 0.581 \\
Connector-100 & 160 & 0.590 & 0.008 & 0.598 \\
Connector-100 & 400 & 0.620 & 0.014 & 0.634 \\
Connector-100 & 800 & 0.599 & 0.021 & 0.620 \\
Connector-100 & 1600 & 0.584 & 0.032 & 0.616 \\
\midrule
MA-Craftax & 16 & 33.583 & 0.006 & 33.589 \\
MA-Craftax & 32 & 33.226 & 0.011 & 33.237 \\
MA-Craftax & 48 & 33.472 & 0.011 & 33.483 \\
\bottomrule
\end{tabular}
\end{table}

\begin{table}[H]
\centering
\caption{Deployment GPU memory, \compass ($G=1$) against \atlas ($G=N$), peak over a single evaluation instance (\texttt{n\_envs}=1). Per-agent search adds well under a megabyte.}
\label{tab:ablation-memory}
\begin{tabular}{lrrrr}
\toprule
Environment & $N$ & \compass ($G=1$) & \atlas ($G=N$) & difference \\
\midrule
Connector   & 100 & \SI{0.49557}{\giga\byte} & \SI{0.49562}{\giga\byte} & \SI{+0.05}{\mega\byte} \\
SMAX        & 60  & \SI{0.95551}{\giga\byte} & \SI{0.95578}{\giga\byte} & \SI{+0.27}{\mega\byte} \\
MA-Craftax  & 3   & \SI{1.08680}{\giga\byte} & \SI{1.08680}{\giga\byte} & $<\SI{0.01}{\mega\byte}$ \\
\bottomrule
\end{tabular}
\end{table}

\section{Does structure-aware grouping beat arbitrary grouping?}
\label{app:ablation-grouping}

Since the partition of grouping is random when $G<N$, it is likely to be suboptimal compared to a well-structured one. The problem is that there is no heuristic to find that partition, which is not practical, so our headline uses $G=N$, which can model any structure-aware grouping: per-agent latents represent any partition as a special case, since agents that should share behaviour converge to the same latent. SMACv2 gives the cleanest test available, because it defines six unit types (marine, marauder, stalker, zealot, zergling, hydralisk), so grouping by type fixes $G=6$ independently of team size and can be compared against an arbitrary index-based partition at the same $G$.

The results show that structure-aware grouping does not reliably help (Tab.~\ref{tab:ablation-grouping}). At $N=30$ it is worse than arbitrary grouping, $0.561$ against $0.606$, and at $N=50$ it is ahead by $0.007$, $0.550$ against $0.543$; every interval overlaps, so neither difference is individually significant. A second evaluation draw at $N=30$ reproduces the direction, $0.618$ for unit type against $0.661$ for arbitrary.

This does not mean that structure-aware grouping cannot work. It answers a narrower question: unit type is not the right grouping. A good grouping may well exist, but it is hard to find, and it is likely to depend on the scenario and the environment, which demands domain knowledge.

\begin{table}[H]
\centering
\caption{Structure-aware versus arbitrary grouping at the same group count on SMAX, episode return with a \num{95}\% bootstrap interval over the \num{128} seeds. Both use the $N=10$ checkpoint, $\lambda=64$ and the step budgets of Tab.~\ref{tab:budgets_main}, and search the unit latent box at $\sigma_0=1$.}
\label{tab:ablation-grouping}
\begin{tabular}{llrr}
\toprule
$N$ & Grouping & $G$ & Episode return \\
\midrule
\multirow{3}{*}{30} & by unit type      & 6  & 0.561 \tiny(0.485, 0.646) \\
                    & arbitrary (index) & 6  & \textbf{0.606} \tiny(0.515, 0.706) \\
                    & arbitrary (index) & 30 & \textbf{0.709} \tiny(0.604, 0.821) \\
\midrule
\multirow{2}{*}{50} & by unit type      & 6  & \textbf{0.550} \tiny(0.459, 0.648) \\
                    & arbitrary (index) & 6  & 0.543 \tiny(0.454, 0.638) \\
\bottomrule
\end{tabular}
\end{table}

\section{Does the advantage survive shifts other than team size?}
\label{app:ablation-ood-stress}

\atlas's out-of-distribution advantage is not limited to team size. Every out-of-distribution result so far varies the number of agents, so we hold the team fixed at the training size $N=23$ and shift the environment instead: the grid grows from $15\times15$ to $40\times40$, $65\times65$ and $90\times90$, and the per-step penalty moves from the $-0.03$ of training to $-0.05$ and $-0.9$. The penalty shift changes what a good solution looks like rather than how large the problem is, because a heavy penalty makes path length dominate the return. Returns are negative wherever the accumulated penalty exceeds the connection reward, so only the comparison within a row is meaningful.

\begin{table}[H]
\centering
\caption{Connector at the training team size $N=23$ under shifts in grid size and step penalty. The $15\times15$ rows are the training grid and serve as the control. Episode return with a \num{95}\% bootstrap interval over the \num{128} seeds. Returns are negative where the step penalty dominates; compare within a row, not across rows.}
\label{tab:ablation-ood-stress}
\begin{tabular}{llrr}
\toprule
Grid & Step penalty & \compass ($G\!=\!1$) & \atlas ($G\!=\!N$) \\
\midrule
$15\times15$ & $-0.05$ & 0.738 \tiny(.732, .743) & 0.738 \tiny(.733, .744) \\
$40\times40$ & $-0.05$ & 0.307 \tiny(.285, .329) & \textbf{0.392} \tiny(.377, .405) \\
$65\times65$ & $-0.05$ & $-0.286$ \tiny($-.340$, $-.231$) & \textbf{0.160} \tiny(.135, .183) \\
$90\times90$ & $-0.05$ & $-1.154$ \tiny($-1.237$, $-1.068$) & {\boldmath\textbf{$-0.172$}} \tiny($-.221$, $-.124$) \\
\midrule
$15\times15$ & $-0.9$ & $-3.457$ \tiny($-3.520$, $-3.395$) & $-3.452$ \tiny($-3.515$, $-3.392$) \\
$40\times40$ & $-0.9$ & $-10.397$ \tiny($-10.680$, $-10.119$) & {\boldmath\textbf{$-9.443$}} \tiny($-9.654$, $-9.234$) \\
$65\times65$ & $-0.9$ & $-19.688$ \tiny($-20.548$, $-18.851$) & {\boldmath\textbf{$-13.592$}} \tiny($-14.017$, $-13.173$) \\
$90\times90$ & $-0.9$ & $-33.407$ \tiny($-34.730$, $-32.075$) & {\boldmath\textbf{$-18.743$}} \tiny($-19.494$, $-18.027$) \\
\bottomrule
\end{tabular}
\end{table}

\atlas is ahead in all six enlarged grids with disjoint intervals (Tab.~\ref{tab:ablation-ood-stress}), and ties with \compass at the training grid. Its margin widens as the shift grows: at $-0.05$ the gap runs from nothing at $15\times15$ to $0.085$ at $40\times40$ and $0.982$ at $90\times90$, and at $-0.9$ from nothing to $0.95$ and $14.66$. The same ordering holds on SMAX at a fixed $10$ units as the map is enlarged beyond the $64\times64$ of training, $1.565$ against $1.403$ at $128$ and $0.544$ against $0.515$ at $256$, though there the intervals overlap. The pattern matches the team-size results, so the mechanism is not specific to agent count: what per-agent latents buy is room to adapt when the deployment instance is unlike the training one, whatever the axis of difference.

%% file: neurips_2026.bbl
\begin{thebibliography}{44}
\providecommand{\natexlab}[1]{#1}
\providecommand{\url}[1]{\texttt{#1}}
\expandafter\ifx\csname urlstyle\endcsname\relax
  \providecommand{\doi}[1]{doi: #1}\else
  \providecommand{\doi}{doi: \begingroup \urlstyle{rm}\Url}\fi

\bibitem[Agarwal et~al.(2021)Agarwal, Schwarzer, Castro, Courville, and
  Bellemare]{agarwal2021precipice}
R.~Agarwal, M.~Schwarzer, P.~S. Castro, A.~Courville, and M.~G. Bellemare.
\newblock Deep reinforcement learning at the edge of the statistical precipice.
\newblock In \emph{Advances in Neural Information Processing Systems}, 2021.
\newblock URL \url{https://arxiv.org/abs/2108.13264}.

\bibitem[Bello et~al.(2017)Bello, Pham, Le, Norouzi, and Bengio]{Bello16}
I.~Bello, H.~Pham, Q.~V. Le, M.~Norouzi, and S.~Bengio.
\newblock Neural combinatorial optimization with reinforcement learning, 2017.
\newblock URL \url{https://openreview.net/forum?id=rJY3vK9eg}.

\bibitem[Bernstein et~al.(2002)Bernstein, Givan, Immerman, and
  Zilberstein]{bernstein2002complexity}
D.~S. Bernstein, R.~Givan, N.~Immerman, and S.~Zilberstein.
\newblock The complexity of decentralized control of markov decision processes.
\newblock \emph{Mathematics of operations research}, 27\penalty0 (4):\penalty0
  819--840, 2002.

\bibitem[Bonnet et~al.(2024)Bonnet, Luo, Byrne, Surana, Abramowitz, Duckworth,
  Coyette, Midgley, Tegegn, Kalloniatis, et~al.]{bonnet2023jumanji}
C.~Bonnet, D.~Luo, D.~J. Byrne, S.~Surana, S.~Abramowitz, P.~Duckworth,
  V.~Coyette, L.~I. Midgley, E.~Tegegn, T.~Kalloniatis, et~al.
\newblock Jumanji: a diverse suite of scalable reinforcement learning
  environments in jax.
\newblock In \emph{The Twelfth International Conference on Learning
  Representations}, 2024.

\bibitem[Chalumeau et~al.(2023)Chalumeau, Surana, Bonnet, Grinsztajn,
  Pretorius, Laterre, and Barrett]{chalumeau2023compass}
F.~Chalumeau, S.~Surana, C.~Bonnet, N.~Grinsztajn, A.~Pretorius, A.~Laterre,
  and T.~Barrett.
\newblock Combinatorial optimization with policy adaptation using latent space
  search.
\newblock \emph{Advances in Neural Information Processing Systems},
  36:\penalty0 7947--7959, 2023.

\bibitem[Chalumeau et~al.(2024)Chalumeau, Lim, Boige, Allard, Grillotti,
  Flageat, Mac{\'e}, Richard, Flajolet, Pierrot, and Cully]{chalumeau2024qdax}
F.~Chalumeau, B.~Lim, R.~Boige, M.~Allard, L.~Grillotti, M.~Flageat,
  V.~Mac{\'e}, G.~Richard, A.~Flajolet, T.~Pierrot, and A.~Cully.
\newblock Qdax: A library for quality-diversity and population-based algorithms
  with hardware acceleration.
\newblock \emph{Journal of Machine Learning Research}, 25\penalty0
  (108):\penalty0 1--16, 2024.

\bibitem[Chalumeau et~al.(2025{\natexlab{a}})Chalumeau,
  Rajaonarivonivelomanantsoa, de~Kock, Formanek, Abramowitz, Mahjoub, Khlifi,
  Du~Toit, Nessir, Shabe, et~al.]{chalumeau2025breaking}
F.~Chalumeau, D.~Rajaonarivonivelomanantsoa, R.~J. de~Kock, J.~C. Formanek,
  S.~Abramowitz, O.~Mahjoub, W.~Khlifi, S.~V. Du~Toit, L.~B. Nessir, R.~Shabe,
  et~al.
\newblock Breaking the performance ceiling in reinforcement learning requires
  inference strategies.
\newblock In \emph{The Thirty-ninth Annual Conference on Neural Information
  Processing Systems}, 2025{\natexlab{a}}.

\bibitem[Chalumeau et~al.(2025{\natexlab{b}})Chalumeau, Shabe, De~Nicola,
  Pretorius, Barrett, and Grinsztajn]{chalumeau2025memento}
F.~Chalumeau, R.~Shabe, N.~De~Nicola, A.~Pretorius, T.~D. Barrett, and
  N.~Grinsztajn.
\newblock Memory-enhanced neural solvers for routing problems.
\newblock In \emph{The Thirty-ninth Annual Conference on Neural Information
  Processing Systems}, 2025{\natexlab{b}}.
\newblock URL \url{https://openreview.net/forum?id=p7WHZy8TCG}.

\bibitem[Choo et~al.(2022)Choo, Kwon, Kim, Jae, Hottung, Tierney, and
  Gwon]{choo2022simulationguided}
J.~Choo, Y.-D. Kwon, J.~Kim, J.~Jae, A.~Hottung, K.~Tierney, and Y.~Gwon.
\newblock Simulation-guided beam search for neural combinatorial optimization.
\newblock In \emph{Advances in Neural Information Processing Systems
  (NeurIPS)}, 2022.
\newblock URL \url{https://arxiv.org/abs/2207.06190}.

\bibitem[de~Witt et~al.(2020)de~Witt, Gupta, Makoviichuk, Makoviychuk, Torr,
  Sun, and Whiteson]{dewitt2020independentlearningneedstarcraft}
C.~S. de~Witt, T.~Gupta, D.~Makoviichuk, V.~Makoviychuk, P.~H.~S. Torr, M.~Sun,
  and S.~Whiteson.
\newblock Is independent learning all you need in the {StarCraft} multi-agent
  challenge?
\newblock \emph{arXiv preprint arXiv:2011.09533}, 2020.
\newblock URL \url{https://arxiv.org/abs/2011.09533}.

\bibitem[Ellis et~al.(2023)Ellis, Cook, Moalla, Samvelyan, Sun, Mahajan,
  Foerster, and Whiteson]{ellis2023smacv2}
B.~Ellis, J.~Cook, S.~Moalla, M.~Samvelyan, M.~Sun, A.~Mahajan, J.~Foerster,
  and S.~Whiteson.
\newblock Smacv2: An improved benchmark for cooperative multi-agent
  reinforcement learning.
\newblock \emph{Advances in Neural Information Processing Systems},
  36:\penalty0 37567--37593, 2023.

\bibitem[Grinsztajn et~al.(2023)Grinsztajn, Furelos-Blanco, Surana, Bonnet, and
  Barrett]{poppy}
N.~Grinsztajn, D.~Furelos-Blanco, S.~Surana, C.~Bonnet, and T.~D. Barrett.
\newblock Winner takes it all: Training performant rl populations for
  combinatorial optimization.
\newblock In \emph{Advances in Neural Information Processing Systems}, 2023.

\bibitem[Guo et~al.(2025)Guo, Shi, Yu, and Fan]{guo2025heterogeneous}
X.~Guo, D.~Shi, J.~Yu, and W.~Fan.
\newblock Heterogeneous multi-agent reinforcement learning for zero-shot
  scalable collaboration.
\newblock \emph{Neurocomputing}, 648:\penalty0 130716, 2025.

\bibitem[Hammond et~al.(2025)Hammond, Craggs, Guo, Foerster, and
  Reid]{hammond2025symmetrybreaking}
R.~Hammond, D.~Craggs, M.~Guo, J.~N. Foerster, and I.~Reid.
\newblock Symmetry-breaking augmentations for ad hoc teamwork.
\newblock In \emph{ICLR 2025 Workshop on Bidirectional Human-AI Alignment},
  2025.
\newblock URL \url{https://openreview.net/forum?id=pEQwTKmcks}.

\bibitem[Hansen and Ostermeier(2001)]{hansen2001cmaes}
N.~Hansen and A.~Ostermeier.
\newblock Completely derandomized self-adaptation in evolution strategies.
\newblock \emph{Evolutionary Computation}, 9\penalty0 (2):\penalty0 159--195,
  2001.
\newblock \doi{10.1162/106365601750190398}.

\bibitem[Hao et~al.(2023)Hao, Mao, Wang, Yang, Li, Zheng, Hao, and
  Wang]{hao2023hpn}
X.~Hao, H.~Mao, W.~Wang, Y.~Yang, D.~Li, Y.~Zheng, J.~Hao, and Z.~Wang.
\newblock Boosting multiagent reinforcement learning via permutation invariant
  and permutation equivariant networks.
\newblock In \emph{The Eleventh International Conference on Learning
  Representations}, 2023.

\bibitem[Hottung et~al.(2022)Hottung, Kwon, and Tierney]{hottung2022efficient}
A.~Hottung, Y.-D. Kwon, and K.~Tierney.
\newblock Efficient active search for combinatorial optimization problems.
\newblock In \emph{International Conference on Learning Representations}, 2022.

\bibitem[Hottung et~al.(2024)Hottung, Mahajan, and Tierney]{hottung2024polynet}
A.~Hottung, M.~Mahajan, and K.~Tierney.
\newblock Polynet: Learning diverse solution strategies for neural
  combinatorial optimization.
\newblock \emph{arXiv preprint arXiv:2402.14048}, Feb 2024.

\bibitem[Hu et~al.(2020)Hu, Lerer, Peysakhovich, and Foerster]{hu2020otherplay}
H.~Hu, A.~Lerer, A.~Peysakhovich, and J.~Foerster.
\newblock "other-play " for zero-shot coordination.
\newblock In \emph{Proceedings of the 37th International Conference on Machine
  Learning}, ICML'20. JMLR.org, 2020.

\bibitem[Iqbal et~al.(2021)Iqbal, De~Witt, Peng, B{\"o}hmer, Whiteson, and
  Sha]{iqbal2021refil}
S.~Iqbal, C.~A.~S. De~Witt, B.~Peng, W.~B{\"o}hmer, S.~Whiteson, and F.~Sha.
\newblock Randomized entity-wise factorization for multi-agent reinforcement
  learning.
\newblock In \emph{International Conference on Machine Learning}, pages
  4596--4606. PMLR, 2021.

\bibitem[Kaelbling et~al.(1998)Kaelbling, Littman, and
  Cassandra]{kaelbling1998planning}
L.~P. Kaelbling, M.~L. Littman, and A.~R. Cassandra.
\newblock Planning and acting in partially observable stochastic domains.
\newblock \emph{Artificial intelligence}, 101\penalty0 (1-2):\penalty0 99--134,
  1998.

\bibitem[Liu et~al.(2021)Liu, Liu, Stone, Garg, Zhu, and
  Anandkumar]{liu2021copa}
B.~Liu, Q.~Liu, P.~Stone, A.~Garg, Y.~Zhu, and A.~Anandkumar.
\newblock Coach-player multi-agent reinforcement learning for dynamic team
  composition.
\newblock In \emph{International Conference on Machine Learning}, pages
  6860--6870. PMLR, 2021.

\bibitem[Liu et~al.(2020)Liu, Yeh, and Schwing]{liu2020pic}
I.-J. Liu, R.~A. Yeh, and A.~G. Schwing.
\newblock Pic: permutation invariant critic for multi-agent deep reinforcement
  learning.
\newblock In \emph{Conference on Robot Learning}, pages 590--602. PMLR, 2020.

\bibitem[Long et~al.(2020)Long, Zhou, Gupta, Fang, Wu, and Wang]{long2020epc}
Q.~Long, Z.~Zhou, A.~Gupta, F.~Fang, Y.~Wu, and X.~Wang.
\newblock Evolutionary population curriculum for scaling multi-agent
  reinforcement learning.
\newblock In \emph{International Conference on Learning Representations}, 2020.

\bibitem[Long et~al.(2024)Long, Wen, Zhai, and
  Zhang]{long2024roleplaylearningadaptive}
W.~Long, W.~Wen, P.~Zhai, and L.~Zhang.
\newblock Role play: Learning adaptive role-specific strategies in multi-agent
  interactions, 2024.
\newblock URL \url{https://arxiv.org/abs/2411.01166}.

\bibitem[Lowe et~al.(2017)Lowe, Wu, Tamar, Harb, Abbeel, and
  Mordatch]{lowe2017multi}
R.~Lowe, Y.~Wu, A.~Tamar, J.~Harb, P.~Abbeel, and I.~Mordatch.
\newblock Multi-agent actor-critic for mixed cooperative-competitive
  environments.
\newblock \emph{Advances in neural information processing systems}, 30, 2017.

\bibitem[Lupu et~al.(2021)Lupu, Cui, Hu, and Foerster]{lupu2021trajectory}
A.~Lupu, B.~Cui, H.~Hu, and J.~Foerster.
\newblock Trajectory diversity for zero-shot coordination.
\newblock In M.~Meila and T.~Zhang, editors, \emph{Proceedings of the 38th
  International Conference on Machine Learning}, volume 139 of
  \emph{Proceedings of Machine Learning Research}, pages 7204--7213. PMLR,
  18--24 Jul 2021.
\newblock URL \url{https://proceedings.mlr.press/v139/lupu21a.html}.

\bibitem[Macfarlane et~al.(2024)Macfarlane, Toledo, Byrne, Duckworth, and
  Laterre]{macfarlane2024spo}
M.~Macfarlane, E.~Toledo, D.~J. Byrne, P.~Duckworth, and A.~Laterre.
\newblock {SPO}: Sequential monte carlo policy optimisation.
\newblock In \emph{The Thirty-eighth Annual Conference on Neural Information
  Processing Systems}, 2024.
\newblock URL \url{https://openreview.net/forum?id=XKvYcPPH5G}.

\bibitem[Mahajan et~al.(2022)Mahajan, Samvelyan, Gupta, Ellis, Sun,
  Rockt{\"a}schel, and Whiteson]{mahajan2022generalization}
A.~Mahajan, M.~Samvelyan, T.~Gupta, B.~Ellis, M.~Sun, T.~Rockt{\"a}schel, and
  S.~Whiteson.
\newblock Generalization in cooperative multi-agent systems.
\newblock \emph{arXiv preprint arXiv:2202.00104}, 2022.

\bibitem[Mahjoub et~al.(2025)Mahjoub, Abramowitz, De~Kock, Khlifi, Du~Toit,
  Daniel, Nessir, Beyers, Formanek, Clark, et~al.]{mahjoub2024sable}
O.~Mahjoub, S.~Abramowitz, R.~J. De~Kock, W.~Khlifi, S.~V. Du~Toit, J.~Daniel,
  L.~B. Nessir, L.~Beyers, J.~C. Formanek, L.~Clark, et~al.
\newblock Sable: a performant, efficient and scalable sequence model for marl.
\newblock In \emph{International Conference on Machine Learning}, pages
  42579--42614. PMLR, 2025.

\bibitem[Mirsky et~al.(2022)Mirsky, Carlucho, Rahman, Fosong, Macke, Sridharan,
  Stone, and Albrecht]{mirsky2022adhoc}
R.~Mirsky, I.~Carlucho, A.~Rahman, E.~Fosong, W.~Macke, M.~Sridharan, P.~Stone,
  and S.~V. Albrecht.
\newblock A survey of ad hoc teamwork research.
\newblock In \emph{Multi-Agent Systems: 19th European Conference, EUMAS 2022,
  D\"{u}sseldorf, Germany, September 14--16, 2022, Proceedings}, pages
  275--293, Berlin, Heidelberg, 2022. Springer-Verlag.
\newblock ISBN 978-3-031-20613-9.
\newblock \doi{10.1007/978-3-031-20614-6_16}.
\newblock URL \url{https://doi.org/10.1007/978-3-031-20614-6_16}.

\bibitem[Muennighoff et~al.(2025)Muennighoff, Yang, Shi, Li, Fei-Fei,
  Hajishirzi, Zettlemoyer, Liang, Cand{\`e}s, and Hashimoto]{muennighoff2025s1}
N.~Muennighoff, Z.~Yang, W.~Shi, X.~L. Li, L.~Fei-Fei, H.~Hajishirzi,
  L.~Zettlemoyer, P.~Liang, E.~Cand{\`e}s, and T.~B. Hashimoto.
\newblock s1: Simple test-time scaling.
\newblock In \emph{Proceedings of the 2025 Conference on Empirical Methods in
  Natural Language Processing}, pages 20286--20332, 2025.

\bibitem[Omari et~al.(2025)Omari, Matthews, Rutherford, and
  Foerster]{omari2025multiagentcraftaxbenchmarkingopenended}
B.~A. Omari, M.~Matthews, A.~Rutherford, and J.~N. Foerster.
\newblock Multi-agent craftax: Benchmarking open-ended multi-agent
  reinforcement learning at the hyperscale.
\newblock \emph{arXiv preprint arXiv:2511.04904}, 2025.

\bibitem[Rashid et~al.(2018)Rashid, Samvelyan, de~Witt, Farquhar, Foerster, and
  Whiteson]{DBLP:journals/corr/abs-1803-11485}
T.~Rashid, M.~Samvelyan, C.~S. de~Witt, G.~Farquhar, J.~N. Foerster, and
  S.~Whiteson.
\newblock {QMIX:} monotonic value function factorisation for deep multi-agent
  reinforcement learning.
\newblock \emph{CoRR}, abs/1803.11485, 2018.
\newblock URL \url{http://arxiv.org/abs/1803.11485}.

\bibitem[Ros and Hansen(2008)]{ros2008simple}
R.~Ros and N.~Hansen.
\newblock A simple modification in {CMA-ES} achieving linear time and space
  complexity.
\newblock In \emph{Parallel Problem Solving from Nature (PPSN X)}, volume 5199
  of \emph{Lecture Notes in Computer Science}, pages 296--305. Springer, 2008.

\bibitem[Ruhdorfer et~al.(2025)Ruhdorfer, Bortoletto, Penzkofer, and
  Bulling]{ruhdorfer2025overcooked}
C.~Ruhdorfer, M.~Bortoletto, A.~Penzkofer, and A.~Bulling.
\newblock The overcooked generalisation challenge, 2025.
\newblock URL \url{https://arxiv.org/abs/2406.17949}.

\bibitem[Rutherford et~al.(2024)Rutherford, Ellis, Gallici, Cook, Lupu,
  Ingvarsson, Willi, Hammond, Khan, de~Witt, et~al.]{rutherford2024jaxmarl}
A.~Rutherford, B.~Ellis, M.~Gallici, J.~Cook, A.~Lupu, G.~Ingvarsson, T.~Willi,
  R.~Hammond, A.~Khan, C.~S. de~Witt, et~al.
\newblock Jaxmarl: Multi-agent rl environments and algorithms in jax.
\newblock \emph{Advances in Neural Information Processing Systems},
  37:\penalty0 50925--50951, 2024.

\bibitem[Salimans et~al.(2017)Salimans, Ho, Chen, Sidor, and
  Sutskever]{salimans2017evolution}
T.~Salimans, J.~Ho, X.~Chen, S.~Sidor, and I.~Sutskever.
\newblock Evolution strategies as a scalable alternative to reinforcement
  learning.
\newblock \emph{arXiv preprint arXiv:1703.03864}, 2017.

\bibitem[Snell et~al.(2024)Snell, Lee, Xu, and Kumar]{snell2024scaling}
C.~Snell, J.~Lee, K.~Xu, and A.~Kumar.
\newblock Scaling llm test-time compute optimally can be more effective than
  scaling model parameters.
\newblock \emph{arXiv preprint arXiv:2408.03314}, 2024.

\bibitem[Wang et~al.(2024)Wang, Rahman, Durugkar, Liebman, and
  Stone]{wang2024nagent}
C.~Wang, A.~Rahman, I.~Durugkar, E.~Liebman, and P.~Stone.
\newblock N-agent ad hoc teamwork.
\newblock In \emph{The Thirty-eighth Annual Conference on Neural Information
  Processing Systems}, 2024.
\newblock URL \url{https://openreview.net/forum?id=q7TxGUWlhD}.

\bibitem[Wang et~al.(2020)Wang, Gupta, Mahajan, Peng, Whiteson, and
  Zhang]{wang2020rode}
T.~Wang, T.~Gupta, A.~Mahajan, B.~Peng, S.~Whiteson, and C.~Zhang.
\newblock Rode: Learning roles to decompose multi-agent tasks.
\newblock \emph{arXiv preprint arXiv:2010.01523}, 2020.

\bibitem[Wu et~al.(2025)Wu, Sun, Li, Welleck, and
  Yang]{wu2025inferencescalinglawsempirical}
Y.~Wu, Z.~Sun, S.~Li, S.~Welleck, and Y.~Yang.
\newblock Inference scaling laws: An empirical analysis of compute-optimal
  inference for problem-solving with language models, 2025.
\newblock URL \url{https://arxiv.org/abs/2408.00724}.

\bibitem[Yourdshahi et~al.(2018)Yourdshahi, Pinder, Dhawan, Marcolino, and
  Angelov]{yourdshahi2018largescaleadhoc}
E.~S. Yourdshahi, T.~Pinder, G.~Dhawan, L.~S. Marcolino, and P.~Angelov.
\newblock Towards large scale ad-hoc teamwork.
\newblock In \emph{2018 IEEE International Conference on Agents (ICA)}, pages
  44--49, 2018.
\newblock \doi{10.1109/AGENTS.2018.8460136}.

\bibitem[Yu et~al.(2022)Yu, Velu, Vinitsky, Gao, Wang, Bayen, and
  Wu]{yu2022mappo}
C.~Yu, A.~Velu, E.~Vinitsky, J.~Gao, Y.~Wang, A.~Bayen, and Y.~Wu.
\newblock The surprising effectiveness of {PPO} in cooperative multi-agent
  games.
\newblock In \emph{Thirty-sixth Conference on Neural Information Processing
  Systems Datasets and Benchmarks Track}, 2022.
\newblock URL \url{https://openreview.net/forum?id=YVXaxB6L2Pl}.

\end{thebibliography}
